\documentclass[preprint,12pt]{elsarticle}

\usepackage{amssymb}
\usepackage{amsmath}
\usepackage{algorithm,algorithmicx,algpseudocode}
\usepackage{subcaption}
\usepackage{booktabs,siunitx}
\usepackage{multirow}
\usepackage{float}
\usepackage{comment}
\usepackage{pifont}
\usepackage{tabularx}   
\usepackage{graphicx}
\usepackage{caption}
\usepackage{array}
\biboptions{numbers,sort&compress}
\usepackage{lineno}
\usepackage{url}

\newcolumntype{C}{>{\centering\arraybackslash}X} 
\newcolumntype{L}{>{\raggedright\arraybackslash}X}      
\usepackage{makecell}

\usepackage{xcolor}
\definecolor{effgain}{RGB}{0,190,130}
\definecolor{effloss}{RGB}{235,80,80}
\newcommand{\gain}[1]{\textcolor{effgain}{(#1)}}

\journal{Advanced Engineering Informatics}

\begin{document}

\begin{frontmatter}



\title{Compact Crack Skeletal Graph Vectorization via Learned Structural-Node Localization for Engineering Analysis} 



\author[inst1]{Qingyu Xian}
\author[inst2]{Weiqin Jiao\corref{cor1}}
\author[inst3]{Liao Jian}
\affiliation[inst1]{organization={Faculty of Electrical Engineering, Mathematics and Computer Science, University of Twente}, 
            city={Enschede},
            country={The Netherlands}
            }
\affiliation[inst2]{organization={Faculty of Geo-Information Science and Earth Observation (ITC), University of Twente},city={Enschede},country={The Netherlands}}
\affiliation[inst3]{organization={School of Civil Engineering and Geomatics, Southwest Petroleum University},city={Chengdu},country={China}}
\cortext[cor1]{Corresponding author. Email: w.jiao@utwente.nl}

\begin{abstract}
Crack masks provide useful pixel-level evidence for infrastructure inspection but do not explicitly encode geometry and topology for downstream engineering analysis. 
Existing graph-based workflows extract crack skeletons and convert them into graphs, but these graphs often inherit skeleton-pixel density, causing node redundancy and increased processing and storage costs. 
Heuristic simplification reduces this redundancy, but its compactness--fidelity balance requires careful parameter tuning. 
To address these limitations, we propose a learning-based framework for compact crack skeletal graph vectorization by formulating structural-node localization as learned sparse-structure prediction. 
A Mamba-based multi-branch network jointly predicts a crack mask, a skeleton mask, and a structural-node heatmap. The latter two are integrated through deterministic construction to produce compact vectorized skeletal graphs. 
The graphs are enriched with topological attributes and engineering measurements to form persistent, queryable records. 
On the CrackSeg9k benchmark, our method reduces node count by about 92--94\% relative to representative dense graph baselines while achieving the lowest Chamfer distance and relative length and width errors with high topological fidelity. 
The graph records reduce record-generation time by 39.4\% and storage by 91.8\% relative to the strongest competing results. 
Controlled comparisons show reduced sensitivity to manually tuned simplification parameters. 
AutoCAD and QGIS demonstrations further show that the graph records support attribute inspection, severity assessment and visualization, and object querying. 
Overall, this work shifts crack graph construction from heuristic simplification toward learning-based structural abstraction and bridges visual crack perception with interoperable engineering analysis workflows.
\end{abstract}


\end{frontmatter}



\section{Introduction}
\label{sec:intro}
Cracks are among the most common and informative surface distresses in pavements and concrete structures, and their assessment is central to infrastructure condition evaluation, deterioration monitoring, and maintenance decision-making~\cite{astmD6433,fhwaLTPPManual,he2026toward}.
In practice, engineering inspection requires not only crack detection but also geometric characteristics such as length and width, topological characteristics such as branching and connectivity, and severity-related information~\cite{ren2026pixel,kaboodkhani2025entropy,strini2022euclidean,zhou2025graph}.

Despite these engineering requirements, deep learning-based crack analysis is still predominantly formulated as a raster segmentation task~\cite{zou2019deepcrack,chu2026cbrformer,bai2026crackdualmamba,he2026toward}.
Crack masks provide valuable pixel-level evidence of damaged regions, but they do not explicitly encode the geometric and topological information required for engineering analysis. Geometric information such as crack length and width, together with topological information such as endpoints, junctions, branching, connectivity, and connected components, remains implicit in the raster representation and requires additional processing to recover or compute.
This creates a gap between pixel-level visual perception and the structured information required for quantitative assessment and downstream engineering workflows.

Skeleton-derived representations provide a natural means of bridging this gap.
In crack measurement and analysis workflows, centerlines or skeletons are commonly extracted from segmented crack regions, or predicted directly, to provide medial geometry for crack length estimation, width measurement, and propagation analysis~\cite{weng2019segment,jin2020vision,chen2024multitask,cai2026end}.
Beyond geometric quantification, the pixel connectivity of crack skeletons also provides access to topological information such as intersections, branching, and relationships between connected crack parts~\cite{tian2019methodology,strini2022euclidean}.
When this skeletal structure is explicitly organized into nodes and edges, it forms a graph representation in which crack geometry and topology can be handled in a unified form.
Strini and Schiavi~\cite{strini2022euclidean} introduced Euclidean graphs as crack-pattern descriptors for refinement, measurement, correlation, and archiving, while Zhou et al.~\cite{zhou2025graph} used graph representations to establish temporal correspondence between crack structures and thereby support pavement-crack change detection.
Together, these studies position skeleton-derived graphs as an intermediate structural layer between crack segmentation and downstream engineering analysis.

However, explicitly representing a pixel-level skeleton as a graph can produce a dense structure in which individual skeleton pixels are retained as graph nodes~\cite{strini2022euclidean}.
Such dense graphs contain large numbers of redundant intermediate nodes along crack paths that contribute little additional structural information, increasing representation complexity and propagating to subsequent graph processing, attribute computation, and persistent storage.
Geometric simplification methods, such as the Douglas--Peucker algorithm~\cite{douglas1973algorithms}, can reduce this redundancy by retaining a subset of representative points along each curve.
However, such simplification relies on hand-designed geometric criteria and manually selected parameters, creating a compactness--fidelity trade-off: insufficient simplification leaves redundant nodes, whereas aggressive simplification can discard important geometric detail.
Achieving an appropriate balance therefore requires careful parameter tuning.
More generally, geometry-based node selection makes the compact graph dependent on the choice of simplification rule and its operating parameters rather than on learned crack-structure characteristics.

This motivates the central question of this work: \emph{can the sparse structural representation of a crack skeleton be learned rather than determined by heuristic geometry-based node selection?}
We address this question by formulating structural-node localization as a learned sparse-structure prediction problem.
Instead of allowing a geometric simplification parameter to determine which structural nodes are retained, the proposed formulation learns sparse structural-node locations from visual cues.
In this way, compact crack graph construction is shifted from heuristic simplification toward learning-based structural abstraction, while the skeleton provides the connectivity needed to form the final node--edge graph.

Based on this formulation, we develop a learning-based framework for compact crack skeletal graph vectorization. A Mamba-based multi-branch network jointly predicts a crack mask, a crack skeleton mask, and a structural-node heatmap. 
The crack mask provides region evidence for width measurement, the skeleton mask provides the medial structure and topology anchors, and the structural-node heatmap identifies structural-node locations that determine the sparse geometric structure of the resulting graph.
The latter two predictions are integrated through deterministic graph construction to produce compact vectorized skeletal graphs.
The constructed graphs are subsequently enriched with explicit topological attributes and derived engineering measurements such as length and width statistics, forming persistent and directly queryable engineering records.

Standard crack-segmentation datasets do not provide the graph annotations required to supervise and evaluate this task.
We therefore derive reference skeletal graphs from the multi-source CrackSeg9k benchmark~\cite{kulkarni2023crackseg9k} using a fixed offline annotation procedure and separately verify their fidelity to the dense ground-truth skeletons.
The proposed framework is then evaluated in terms of graph compactness, geometric and topological fidelity, crack length- and width-measurement errors, and processing and storage costs.
Controlled comparison with geometric simplification evaluates whether learned structural-node selection reduces reliance on manually tuned simplification parameters, while AutoCAD and QGIS demonstrations assess whether the resulting enriched graph records support direct attribute inspection, standards-based severity assessment and visualization, and object querying and filtering within engineering software workflows.
Together, these evaluations examine both the scientific value of learning-based structural abstraction for compact skeletal-graph vectorization and the practical role of the resulting graph records as an information layer between pixel-level crack segmentation and downstream engineering analysis.

The main contributions of this work are as follows:
\begin{itemize}
    \item To the best of our knowledge, we propose the first learning-based framework for compact crack skeletal graph vectorization, where learned structural nodes are integrated with a predicted skeleton to replace heuristic geometry-based node selection and reduce reliance on manually tuned simplification parameters.
    \item We develop an enriched skeletal graph record that stores compact crack geometry, explicit topology, and derived engineering measurements in a persistent, directly queryable form for topology-aware and quantitative crack analysis.
    \item Extensive experiments on the large-scale, multi-source CrackSeg9k benchmark show that the learned crack graphs substantially reduce graph complexity while preserving strong geometric and topological fidelity, with notably reduced processing and storage costs.
    \item We demonstrate the practical interoperability of the resulting graph records in AutoCAD and QGIS, supporting direct attribute inspection, standards-based severity assessment and visualization, and object querying and filtering within engineering software workflows.
\end{itemize}

\section{Related work}
\label{sec:related}

We review related work from three perspectives that are directly relevant to the proposed learning-based compact skeletal graph framework. 
First, we discuss crack segmentation methods, which provide the raster basis for subsequent crack measurement and analysis.
Second, we review crack measurement and analysis workflows that derive geometric and topological information from centerline or skeleton representations, including recent methods that predict these medial representations directly.
Third, we review crack graph construction and related vectorization methods, focusing on how explicit graph structures organize geometric and topological information and how existing approaches differ from the proposed learned compact graph construction.

\subsection{Crack segmentation}

Deep learning has substantially improved pixel-level crack localization. Early fully convolutional models such as DeepCrack learned hierarchical features for low-contrast and discontinuous crack patterns \cite{zou2019deepcrack}, and subsequent work has addressed increasingly practical inspection settings, including high-resolution bridge images, hydraulic concrete, vehicle-based road surveys, tunnel linings, and cross-domain UAV field inspection \cite{chu2026cbrformer,zhao2026dsrcam,bai2026crackdualmamba,li2026tunnel,he2026toward}. 
Recent segmentation architectures further focus on robustness, weak supervision, boundary refinement, thin-crack continuity, and fine-grained or zero-shot generalization \cite{guo2026dual,hou2026minimum,joo2025facs,goo2024hybrid,li2026context}. 
In parallel, lightweight and real-time networks have been developed for mobile or embedded inspection platforms, including Mamba-based, CNN--Transformer, semantic-guided high-resolution, YOLO-based, and serial--parallel crack segmentation models \cite{liu2026scsegamba,wang2025efficientcracknet,li2023realtime,liu2026realtimeconcrete,liu2024spcracknet}. 
Datasets and benchmark resources such as DeepCrack \cite{zou2019deepcrack} and CrackSeg9k \cite{kulkarni2023crackseg9k} reflect the progression from curated raster crack datasets to larger multi-source crack segmentation benchmarks.

Crack masks provide valuable pixel-level evidence of damaged regions, but they do not explicitly encode the geometric and topological information required for downstream engineering analysis.
Such information must therefore be recovered or computed through additional structural processing.
This motivates crack measurement and analysis methods based on centerline or skeleton representations, which are reviewed next.

\subsection{Crack measurement and skeleton/centerline prediction}

Engineering crack assessment extends beyond localization to geometric, topological, and severity-related characterization.
Vision-based inspection methods commonly estimate geometric quantities such as crack length, width, contour, area, and propagation direction, together with severity-related indicators~\cite{weng2019segment,jin2020vision,ren2026pixel,giulietti2025automated,duan2026adaptive,ranyal2024enhancing,zaheer2026multitasking}.
Topological characteristics, including intersections, branching, connectivity, and relationships among connected crack parts, are also important~\cite{tian2019methodology,strini2022euclidean,kaboodkhani2025entropy}.
These quantities and relationships are not explicitly available as structured information in a crack mask alone and therefore require additional geometric or topological processing.

A common basis for such analysis is a medial centerline or skeleton representation derived from the detected crack region.
Weng et al.~\cite{weng2019segment}, for example, extracted a crack skeleton through morphological processing, decomposed it into crack segments, and used the skeleton for length and width measurement.
Jin et al.~\cite{jin2020vision} obtained the main crack skeleton through medial-axis skeletonization followed by pruning to estimate crack propagation direction and width, while Giulietti et al.~\cite{giulietti2025automated} extracted crack centerlines from segmented regions using ridge detection for subsequent length and width measurement.
Skeleton connectivity can further be used to recover intersections, branching, and relationships between connected crack parts~\cite{tian2019methodology,strini2022euclidean}.
Together, these studies show that centerline and skeleton representations provide a useful intermediate structure for recovering crack geometry and topology from raster predictions.

Rather than deriving the medial structure from a predicted crack mask through conventional image-processing operations, recent methods have begun to predict centerlines or skeletons directly.
Chen et al.~\cite{chen2024multitask} jointly predicted crack masks and centerlines and showed that improved centerline estimation reduced errors in subsequent crack-width measurement.
Cai et al.~\cite{cai2026end} further trained a dedicated skeleton-prediction model to obtain crack centerlines for automated pavement length and width quantification.
These approaches move skeletal extraction from hand-crafted image processing toward learned prediction, but their outputs remain dense raster centerline or skeleton representations.
To make the geometry and connectivity of these skeletal structures explicit and directly accessible for downstream analysis, subsequent studies have further represented them as graphs, as reviewed next.

\subsection{Crack graph construction and vectorization}


Once a crack centerline or skeleton has been obtained, graph representations provide a natural means of explicitly organizing its geometry and topology for downstream engineering analysis.
\citet{strini2022euclidean} converted skeletonized crack patterns into Euclidean graphs by representing skeleton pixels as vertices and their spatial connectivity as graph edges, enabling geometric and topological analyses such as crack-length and branching measurement, width-guided characterization, temporal correlation, and machine-readable documentation.
However, directly mapping raster skeletons to graphs produces a highly dense representation: their example graph contained 49,577 vertices, including 45,999 degree-two intermediate vertices.
To reduce path-search cost, they further introduced an equivalent weighted graph by removing all degree-two vertices, but this simplification also discards the intermediate coordinates that describe the detailed crack-path geometry.
More recently, \citet{pereira2025topological} constructed pixel-adjacency graphs from skeletonized crack-segmentation outputs to identify branch points and closed loops for pavement deterioration assessment and maintenance decision-making.
Their graph therefore remains a dense pixel-level representation and is primarily used for topological quantification, rather than as a compact vectorized record of crack geometry and topology.
Together, these studies demonstrate the value of explicit skeletal graphs for bridging crack segmentation and engineering analysis, but leave open how to obtain a compact vectorized graph that preserves both detailed crack geometry and topology without retaining the full pixel-level density of the skeleton.

Related vectorization studies further demonstrate the value of persistent vector representations for downstream engineering analysis.
Chudasama et al.~\cite{chudasama2024automated} converted detected bedrock-fracture traces into vector polylines using ridge extraction and topological connectivity, enabling orientation and length-frequency analysis.
López et al.~\cite{lopez2026uav} transformed pavement-defect masks into compact georeferenced vector polygons for GIS-based inspection and spatial analysis.
These studies demonstrate the broader value of persistent vector representations for downstream engineering analysis, but in related tasks based on fracture polylines or defect polygons rather than skeletal crack graphs. In branched crack networks, skeletal graphs provide a more natural representation by explicitly preserving junctions, connectivity, and branch-level topology.


These studies show that explicit graph representations are valuable for downstream crack analysis, but also expose a central challenge in compact crack graph construction: how to substantially reduce redundant intermediate nodes while retaining the geometric detail required for downstream analysis without relying on heuristic geometric rules or carefully tuned simplification parameters.
Our work addresses this problem by learning sparse structural-node locations from visual evidence and integrating them with a predicted skeleton, shifting compact graph construction from heuristic simplification toward learned structural abstraction while producing an explicit vectorized graph representation for downstream engineering analysis.

\begin{figure}[!tp]
    \centering
    \includegraphics[
    width=1.0\linewidth, trim=40mm 15mm 40mm 15mm, clip
    ]{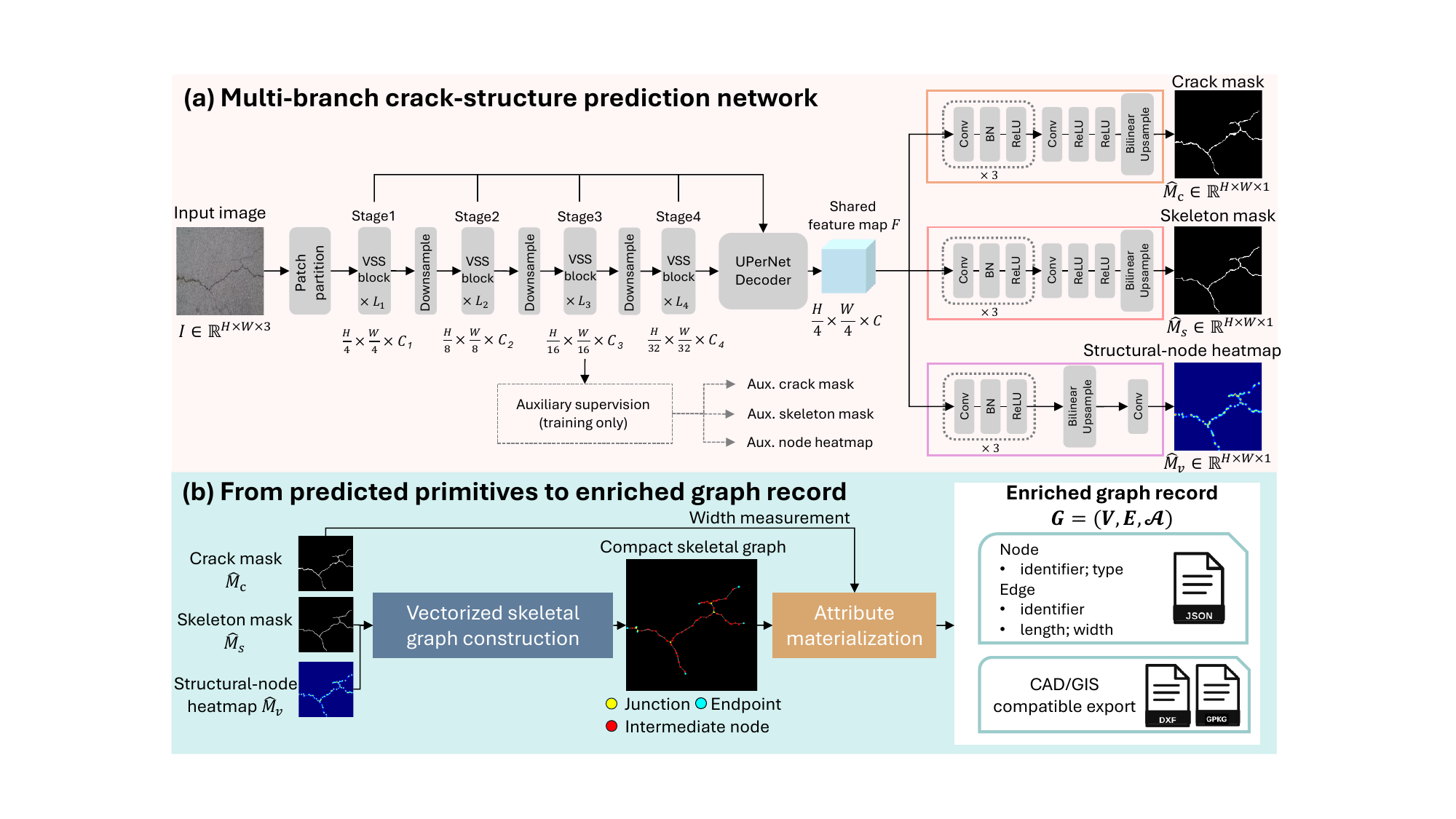}
    \caption{Overview of the proposed learning-based crack skeletal-graph vectorization framework.
    (a) The multi-branch crack-structure prediction network uses a VMamba backbone and UPerNet decoder to extract and fuse hierarchical image features, followed by three parallel branches that predict the crack mask, skeleton mask, and structural-node heatmap.
    An auxiliary branch provides deep supervision during training and is discarded at inference.
    (b) The predicted skeleton and structural-node heatmap are integrated through learned-node-guided graph construction to produce a compact skeletal graph.
    The predicted crack mask provides region evidence for width measurement during attribute materialization, and the resulting geometry, topology, and engineering measurements are stored in the enriched graph record $G=(V,E,\mathcal{A})$, which can be exported to CAD/GIS-compatible formats.
    }
    \label{fig:method_overview}
\end{figure}

\section{Methodology}
\label{sec:method}

\subsection{Overview}
\label{subsec:method_overview}

Given a crack image $I \in \mathbb{R}^{H \times W \times 3}$, the proposed framework generates an enriched vectorized skeletal graph
\begin{equation}
    G=(V,E,\mathcal{A}),
\end{equation}
where $V$ denotes a compact set of graph nodes, $E$ denotes vectorized crack-path edges, and $\mathcal{A}$ stores persistent engineering attributes associated with the graph.
In addition to node coordinates and graph connectivity, the record stores node identifiers and roles, including endpoints, junctions, and retained intermediate structural nodes, together with connected-component identifiers, crack-path lengths, and edge-level width statistics.
Once these attributes are materialized, $G$ forms a standalone structured record that can directly support quantitative and topology-aware crack analysis, attribute querying, and CAD/GIS workflows.

The framework consists of two stages, as summarized in Fig.~\ref{fig:method_overview}.
In the first stage (Fig.~\ref{fig:method_overview}(a)), a multi-branch crack-structure prediction network jointly predicts a crack mask, a crack skeleton mask, and a structural-node heatmap.
In the second stage (Fig.~\ref{fig:method_overview}(b)), the predicted structural nodes and skeleton are integrated to form a compact vectorized skeletal graph.
Graph topology and length attributes are obtained directly from the constructed graph, whereas width statistics are computed jointly from the constructed graph and predicted crack mask.
The resulting geometry, topology, and derived measurements are stored together in $\mathcal{A}$.

\subsection{Multi-branch crack-structure prediction network}
\label{subsec:crack_structure_network}

The network is designed to predict three complementary forms of crack information from a shared image representation.
The crack mask describes the damaged region required for width measurement, the skeleton mask captures the medial structure required for graph connectivity, and the structural-node heatmap provides sparse geometric locations for compact graph construction.
Rather than predicting these quantities sequentially, the three tasks are implemented as parallel branches sharing the same multi-scale image features, as shown in Fig.~\ref{fig:method_overview}(a).

\subsubsection{Shared multi-scale feature extraction}
\label{subsubsec:shared_features}

Cracks are typically thin and spatially extended structures, whose representation requires fine local geometric detail together with contextual information over relatively long distances.
We therefore adopt VMamba~\cite{liu2024vmamba} as the visual backbone $B(\cdot)$, whose visual state-space formulation enables efficient long-range dependency modeling while providing hierarchical feature representations suitable for dense prediction.

Given an input crack image $I \in \mathbb{R}^{H \times W \times 3}$, the backbone extracts four levels of multi-scale features:
\begin{equation}
    \{F_i\}_{i=1}^{4}=B(I),
    \qquad
    F_i \in
    \mathbb{R}^{\frac{H}{2^{i+1}}
    \times
    \frac{W}{2^{i+1}}
    \times C_i},
\end{equation}
where $C_i$ denotes the number of channels at the $i$-th feature level.
The four feature levels therefore have spatial resolutions of
$1/4$, $1/8$, $1/16$, and $1/32$ of the input image, respectively.
This hierarchy provides progressively larger receptive contexts while retaining higher-resolution features for fine spatial details.

The backbone features are subsequently fused by a UPerNet decoder~\cite{xiao2018upernet}:
\begin{equation}
    F = D_{\mathrm{UPer}}\!\left(\{F_i\}_{i=1}^{4}\right),
    \qquad
    F \in
    \mathbb{R}^{\frac{H}{4}\times\frac{W}{4}\times C},
\end{equation}
where $F$ denotes the shared feature map used by the three prediction branches.
UPerNet combines pyramid pooling on the highest-level feature with an FPN-style top-down pathway, integrating high-level contextual information with finer spatial features.
This multi-scale fusion is well suited to the complementary requirements of the three prediction tasks: capturing extended crack regions, preserving narrow medial structures, and localizing sparse structural nodes.

\subsubsection{Parallel crack, skeleton, and structural-node prediction}
\label{subsubsec:parallel_prediction}

Three task-specific heads operate in parallel on the shared feature map $F$:
\begin{equation}
    \hat{M}_c = H_c(F), \qquad
    \hat{M}_s = H_s(F), \qquad
    \hat{M}_v = H_v(F),
\end{equation}
where $\hat{M}_c$ and $\hat{M}_s$ denote the predicted crack-region and skeleton maps, respectively, and $\hat{M}_v$ denotes the structural-node heatmap.

The crack and skeleton branches use the same lightweight segmentation architecture with separate parameters.
Each branch first applies three successive $3\times3$ convolution--batch-normalization--ReLU layers to refine the shared UPerNet feature.
A compact prediction block consisting of a $3\times3$ convolution, ReLU activation, and a final $1\times1$ classifier then generates binary segmentation logits, which are subsequently bilinearly upsampled by a factor of four to the input resolution. 
The structural-node branch shares the same three-layer feature-refinement design but employs a different prediction head.
Specifically, the refined feature is directly enlarged to the input resolution through a single \(4\times\) bilinear upsampling operation, followed by a \(3\times3\) convolution that produces a single-channel structural-node heatmap. 

Instead of supervising structural nodes as isolated binary pixels, each reference node is represented by a Gaussian response centered at its location.
Compared with a one-pixel binary target, this representation spreads positive supervision over a local neighborhood, reducing the extreme sparsity of the target and providing a graded localization signal for nearby pixels.
Gaussian heatmap regression is widely used for sparse keypoint localization in human pose estimation~\cite{xiao2018simple}, and related vertex-heatmap representations have also been adopted for learned polygonal vectorization in remote sensing~\cite{jiao2025ldpoly,jiao2026acpvnet}.
It also keeps node prediction in the same image coordinate system as the crack and skeleton masks, facilitating their subsequent integration during graph construction.
At inference time, local maxima of \(\hat{M}_v\) are extracted as structural-node candidates and processed by the graph-construction procedure described in Sec.~\ref{subsec:graph_reconstruction}.

\subsubsection{Multi-task supervision}
\label{subsubsec:multitask_supervision}

The three prediction branches are trained jointly, with task-specific losses jointly optimizing the shared feature extractor and the corresponding prediction heads.
Binary crack and skeleton prediction are supervised using cross-entropy losses,
$\mathcal{L}_{c}$ and $\mathcal{L}_{s}$, respectively, whereas the structural-node heatmap is trained by mean-squared-error regression,
$\mathcal{L}_{v}$, between the sigmoid-normalized prediction and the reference heatmap.

To facilitate optimization of the shared feature extractor, we follow the auxiliary-supervision strategy introduced in PSPNet~\cite{zhao2017pyramid} by attaching a lightweight auxiliary head to an intermediate backbone feature during training.
The auxiliary head contains a single convolutional refinement layer followed by task-specific predictors for the same three targets.
The auxiliary branch provides deep supervision during training and is discarded at inference.
The total training objective is
\begin{equation}
\begin{split}
    \mathcal{L} =\;&
    \mathcal{L}_{c}
    + \mathcal{L}_{s}
    + 10\,\mathcal{L}_{v} \\
    &+ 0.4\,\mathcal{L}_{c}^{\mathrm{aux}}
    + 0.4\,\mathcal{L}_{s}^{\mathrm{aux}}
    + 4\,\mathcal{L}_{v}^{\mathrm{aux}} .
\end{split}
\end{equation}
The structural-node loss is assigned a larger weight to account for the sparsity of the heatmap target, while all auxiliary losses are weighted at $0.4$ of their corresponding main losses following the standard deep-supervision setting.

\subsection{Vectorized skeletal graph construction and attribute materialization}
\label{subsec:graph_reconstruction}

\begin{figure}[!tp]
    \centering
    \includegraphics[
    width=1.0\linewidth 
    ]{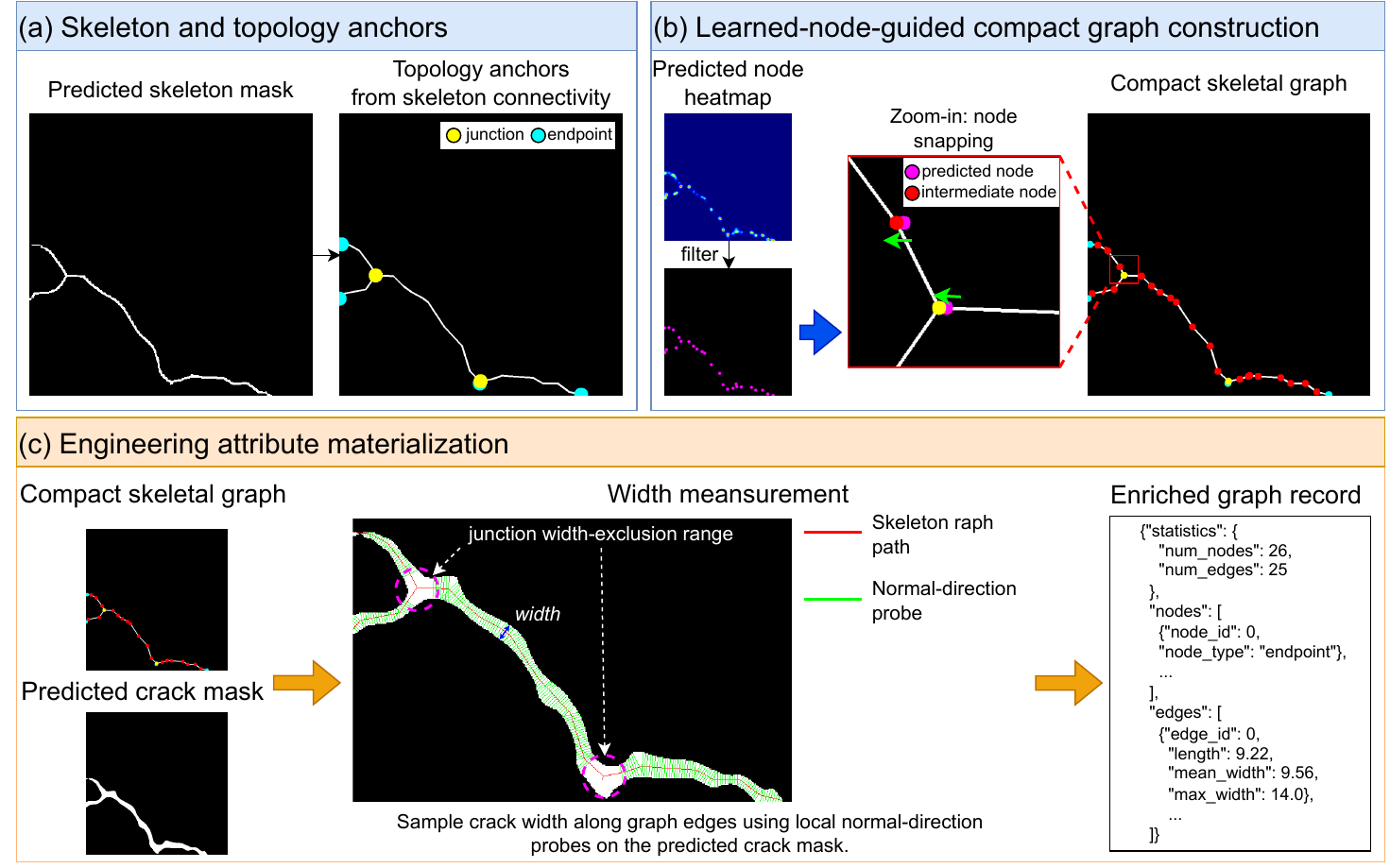}
    \caption{
    Vectorized skeletal graph construction and engineering attribute materialization.
    (a) Endpoints and junctions are recovered from the predicted skeleton as topology anchors.
    (b) Structural-node predictions are filtered and aligned with the skeleton, and the retained intermediate nodes are combined with the topology anchors to form the compact vectorized skeletal graph.
    (c) Graph topology and length attributes are obtained from the constructed graph, while edge-level width statistics are computed along the graph paths using the predicted crack mask; samples near junctions are excluded to avoid ambiguous measurements.
    The resulting geometry, topology, identifiers, and engineering measurements are stored in the enriched graph record $G=(V,E,\mathcal{A})$.
    }
    \label{fig:graph_reconstruction}
\end{figure}

The construction stage integrates the predicted skeleton mask $\hat{M}_s$ and structural-node heatmap $\hat{M}_v$ to form a compact vectorized skeletal graph, while the crack-region prediction $\hat{M}_c$ is used to materialize width attributes.
The key principle is to separate topology recovery from intermediate geometric-node selection: graph connectivity is recovered from the predicted skeleton, whereas the intermediate nodes retained along crack paths are determined by the learned structural-node predictions rather than by an inference-time geometric simplification rule.
The construction process is illustrated in Fig.~\ref{fig:graph_reconstruction}.

\subsubsection{Skeleton and topology anchors}
\label{subsubsec:dense_skeleton_graph}

The predicted skeleton mask is first binarized and, where necessary, thinned to a one-pixel-wide skeleton $\hat{S}$.
Local skeleton connectivity is determined from the 8-neighbor pixel neighborhood, with the degree of each skeleton pixel defined as the number of neighboring skeleton pixels.
Degree-one pixels correspond to endpoints, whereas pixels with degree greater than two identify junction locations at crack branches.
These endpoints and junctions serve as topology anchors that define crack connectivity and branching structure and partition the skeleton into maximal crack paths whose interior pixels have degree two.
Closed skeleton components without endpoints or junctions are handled as cyclic paths.
Although these paths preserve the detailed crack geometry, their degree-two skeleton pixels form an overly dense representation if retained directly as graph nodes.
The next step therefore uses the learned structural-node predictions to select a sparse set of intermediate locations along these paths for compact graph construction.

\subsubsection{Learned-node-guided compact graph construction}
\label{subsubsec:chain_simplification}

We first apply non-maximum suppression to extract local maxima from the predicted structural-node heatmap, and retain only candidates with confidence scores above a threshold $\tau_v$.
These node candidates are projected onto their nearest locations on the skeleton, subject to a maximum snapping distance $d_{\mathrm{snap}}$.
Candidates matched to existing topology anchors are consolidated with those anchors, while for the remaining candidates, their snapped locations on the skeleton are retained as intermediate structural nodes.

Consider an anchor-bounded crack path
\[
P=(a_{\mathrm{s}},p_1,\ldots,p_n,a_{\mathrm{t}}),
\]
where $a_{\mathrm{s}}$ and $a_{\mathrm{t}}$ are the terminal topology anchors (endpoints or junctions of the skeleton), and $p_1,\ldots,p_n$ are the degree-two skeleton pixels along the path.
After snapping and anchor consolidation, the compact path is represented as
\begin{equation}
    \tilde{P}=
    (a_{\mathrm{s}},q_1,\ldots,q_m,a_{\mathrm{t}}),
\end{equation}
where $\{q_1,\ldots,q_m\}$ are the intermediate structural nodes retained along the path, ordered according to their positions along the crack path, with $m \ll n$.
Consecutive nodes in $\tilde{P}$ define the edges of the compact vectorized graph.

In this formulation, the skeleton preserves crack connectivity and branching topology, while the learned structural nodes determine the compact geometric representation along each crack path based on image cues rather than hand-crafted geometric rules.

\subsubsection{Engineering attribute materialization}
\label{subsubsec:width_attribution}

After the compact graph is constructed, its engineering attributes are computed and stored in $\mathcal{A}$.
Each node is assigned an identifier and a structural role, including endpoint, junction, or retained intermediate node, and connected-component identifiers are obtained directly from the constructed graph topology.

Geometric lengths are computed from the stored graph paths.
For an edge polyline
$e=(\mathbf{p}_1,\ldots,\mathbf{p}_{T_e})$,
its length is
\begin{equation}
    L_e=
    \sum_{t=1}^{T_e-1}
    \left\|
    \mathbf{p}_{t+1}-\mathbf{p}_{t}
    \right\|_2 .
\end{equation}

Width attributes additionally use the predicted crack mask $\hat{M}_c$.
Points are sampled along each constructed graph path.
At each sample location, the local graph tangent defines the normal direction, and the crack boundaries are searched along the two opposite normal directions to obtain the local width.
Because crack-width estimation near junctions is ambiguous and can be distorted by intersecting branches~\cite{liu2025neighborhood}, samples within a junction-specific exclusion range are omitted.
The exclusion radius is determined from the local crack-mask distance transform at each junction, and sample proximity is evaluated by graph-geodesic distance along the constructed graph.
The resulting measurements are summarized as compact edge-level statistics, including mean width $\bar{w}_e$ and maximum width $w_e^{\max}$, together with the location of the maximum-width sample when required.
When an image-to-physical scale is available, the stored length and width attributes can be converted to physical units.

The resulting record
$G=(V,E,\mathcal{A})$
therefore combines compact crack geometry, explicit topology, node and component identifiers, and derived engineering measurements in a form that can be directly queried or exported to downstream engineering software.

\section{Experiments}
\subsection{Datasets}
\label{subsec:datasets}

We conduct experiments on CrackSeg9k~\cite{kulkarni2023crackseg9k}, a large-scale, public multi-source crack-segmentation benchmark that integrates 9,159 images from ten open-source datasets. 
The source-wise composition of the benchmark is summarized in Table~\ref{tab:crackseg9k_composition}. 
The dataset covers diverse inspection scenarios and substantial variation in surface type, imaging conditions, crack width, and crack pattern, including linear, branched, and web-like cracks as well as non-crack samples.
Its multi-source composition makes it suitable for evaluating crack vectorization across heterogeneous imaging conditions rather than a single acquisition scenario.
We directly use the official CrackSeg9k training and test sets without further partitioning, with all samples standardized to \(400\times400\) pixels.
Because CrackSeg9k provides raster crack annotations but no skeletal-graph annotations, we derive reference skeleton masks and graph annotations from the binary crack masks.

\begin{table}[t]
\centering
\caption{Composition of CrackSeg9k. Source-wise statistics are reported according to the original benchmark~\cite{kulkarni2023crackseg9k}.}
\label{tab:crackseg9k_composition}
\resizebox{\columnwidth}{!}{
\begin{tabular}{lccl}
\toprule
\textbf{Source dataset} & \textbf{Size} & \textbf{Original resolution} & \textbf{Scene / surface type} \\
\midrule
Masonry & 240 & $224 \times 224$ & Masonry walls \\
CFD & 118 & $480 \times 320$ & Urban road surfaces \\
CrackTree200 & 175 & $800 \times 600$ & Pavement cracks \\
Volker & 427 & $512 \times 512$ & Pavement and building cracks \\
DeepCrack & 443 & $544 \times 384$ & Pavement and building cracks \\
Ceramic & 100 & $256 \times 256$ & Ceramic building facades \\
SDNET2018 & 1411 & $4032 \times 3024$ & Concrete decks, walls, and pavements \\
Rissbilder & 2736 & $512 \times 512$ & Architectural cracks \\
Crack500 & 3126 & $2000 \times 1500$ & Campus pavement cracks \\
GAPS384 & 383 & $640 \times 540$ & Pavement distress images \\
\bottomrule
\end{tabular}
}
\end{table}

\paragraph{Reference graph construction and validation.}
A compact reference graph is derived from each ground-truth crack mask using a fixed offline procedure.
Each mask is first skeletonized into a one-pixel-wide skeleton.
Endpoints and junctions are identified from local skeleton connectivity and used as topology anchors to partition the skeleton into anchor-bounded crack paths.
Douglas--Peucker (DP) simplification is then applied only to the degree-two interiors of these paths while preserving all topology anchors.
We empirically set the tolerance to $\epsilon=2$ pixels as a practical balance between graph compactness and geometric fidelity, and keep it fixed for all samples.
The resulting reference graph therefore contains the skeleton-derived endpoints and junctions together with a sparse set of intermediate nodes describing the crack-path geometry.
Because the skeleton is derived directly from the ground-truth crack mask, it provides a reliable reference geometry on which a fixed geometry-based simplification can be applied.
Training reference graphs are used to construct the structural-node heatmap targets, whereas the test reference graphs are used for graph-level evaluation.

Before using the resulting graphs as reference annotations, we verify that this fixed offline construction removes raster redundancy while preserving the geometry and topology of the dense ground-truth skeleton.
Table~\ref{tab:reference_graph_fidelity} compares the compact reference graphs with the corresponding one-pixel dense skeletons before simplification using node reduction, Chamfer distance, relative length difference, and Crack Topology Score (CTS). The latter three metrics are defined in Sec.~\ref{subsec:evaluation_metrics}.

\begin{table}[t]
\centering
\caption{
Fidelity of the reference-graph construction from ground-truth crack masks.
The table reports the reduction in representation complexity together with geometric, length, and topological fidelity relative to the dense ground-truth skeleton.
}
\label{tab:reference_graph_fidelity}

\setlength{\tabcolsep}{6pt}
\renewcommand{\arraystretch}{1.12}

\resizebox{\textwidth}{!}{%
\begin{tabular}{lccccc}
\toprule
\makecell{Reference\\construction}
& \makecell{Nodes\\(Dense $\rightarrow$ Ref.)}
& \makecell{Node reduction\\(\%) $\uparrow$}
& \makecell{Chamfer to\\dense skeleton $\downarrow$}
& \makecell{Rel. length\\difference $\downarrow$}
& CTS $\uparrow$ \\
\midrule

DP ($\epsilon=2$)
& 388.91 $\rightarrow$ 26.45
& 93.2
& 0.45
& 0.055
& 1.000 \\

\bottomrule
\end{tabular}%
}
\end{table}

Despite removing 93.2\% of the dense skeleton nodes, the reference construction introduces only a 0.45-pixel Chamfer distance and a 5.5\% relative length difference while preserving the source topology with $\mathrm{CTS}=1.000$.
This verifies that the fixed procedure provides a compact representation of the ground-truth skeleton suitable as a reference for structural-node supervision and graph-level evaluation.
Such high fidelity is possible because the skeleton is derived from the ground-truth mask and therefore provides reliable crack geometry for geometry-based simplification.
The effect of skeleton quality on geometry-based simplification when applied to predicted skeletons is examined separately in Sec.~\ref{subsubsec:skeleton_quality}.

\subsection{Evaluation metrics}
\label{subsec:evaluation_metrics}

We evaluate the proposed framework from four complementary aspects: crack-mask quality, graph representation quality, crack measurement accuracy, and processing and storage efficiency.
Graph representation quality is further assessed in terms of graph compactness, geometric fidelity, and topological fidelity.
Let $M_p$ and $M_g$ denote the predicted and ground-truth crack masks, respectively, and let $G_p=(V_p,E_p)$ and $G_r=(V_r,E_r)$ denote the predicted and reference graphs.

\paragraph{Crack-mask quality}
The predicted crack-region mask is evaluated using intersection over union (IoU):
\begin{equation}
    \mathrm{IoU}(M_p,M_g)
    =
    \frac{|M_p\cap M_g|}
    {|M_p\cup M_g|}.
\end{equation}
Crack IoU measures the pixel-level quality of the crack-region prediction used for subsequent width measurement.

\paragraph{Graph representation quality}
We evaluate the graph representation from the complementary perspectives of compactness, geometric fidelity, and topological fidelity.

\textit{Graph compactness.}
The representation complexity of a graph is first described by its number of unique nodes,
\begin{equation}
    N(G)=|V|.
\end{equation}
We report the average predicted and reference node counts per image.
Because a small node count alone may also indicate over-simplification, we additionally use the normalized node-count error
\begin{equation}
    D_N=
    \frac{\sum_{i=1}^{M}|N_{p,i}-N_{r,i}|}
    {\sum_{i=1}^{M}N_{r,i}},
\end{equation}
where $M$ is the number of evaluated images and $N_{p,i}$ and $N_{r,i}$ are the predicted and reference node counts for image $i$.
Lower $D_N$ indicates a smaller deviation from the reference graph complexity while penalizing both excessive and insufficient simplification.

\textit{Geometric fidelity.}
The geometric discrepancy between predicted and reference crack paths is evaluated using symmetric Chamfer distance~\cite{fan2017point}.
To compare the vectorized paths independently of their node placement, each graph is decomposed into crack paths and uniformly sampled along arc length to obtain point sets $S_p$ and $S_r$.
The symmetric Chamfer distance then measures the average nearest-point distance between the two sampled path sets in both directions:
\begin{equation}
\begin{split}
    \mathrm{CD}(G_p,G_r)
    =
    \frac{1}{2}
    \Bigg(
    &\frac{1}{|S_p|}
    \sum_{\mathbf{x}\in S_p}
    \min_{\mathbf{y}\in S_r}
    \|\mathbf{x}-\mathbf{y}\|_2 \\
    +
    &\frac{1}{|S_r|}
    \sum_{\mathbf{y}\in S_r}
    \min_{\mathbf{x}\in S_p}
    \|\mathbf{y}-\mathbf{x}\|_2
    \Bigg).
\end{split}
\end{equation}
Lower Chamfer distance indicates closer spatial correspondence between the predicted and reference crack paths.

\textit{Topological fidelity.}
We use the Crack Topology Score (CTS)~\cite{hyeon2025evaluating} to evaluate the topological fidelity of the constructed crack structure.
Predicted and reference graph edges are first rasterized into one-pixel-wide skeleton masks and separated into connected crack segments.
Following the CTS buffered segment-matching protocol, Precision of Crack Segments (PCS) and Recall of Crack Segments (RCS) measure the length-weighted proportions of successfully matched predicted and reference segments:
\begin{equation}
    \mathrm{PCS}
    =
    \frac{\sum_i |P_i|\,m(P_i,\mathcal{C})}
    {\sum_i |P_i|},
    \qquad
    \mathrm{RCS}
    =
    \frac{\sum_j |C_j|\,m(C_j,\mathcal{P})}
    {\sum_j |C_j|},
\end{equation}
where $\{P_i\}$ and $\{C_j\}$ denote predicted and reference crack segments, respectively, and $m(\cdot,\cdot)$ indicates whether a segment satisfies the buffered-overlap matching criterion.
CTS is the harmonic mean of PCS and RCS:
\begin{equation}
    \mathrm{CTS}
    =
    \frac{2\,\mathrm{PCS}\,\mathrm{RCS}}
    {\mathrm{PCS}+\mathrm{RCS}}.
\end{equation}
A higher CTS indicates better preservation of crack topology.

\paragraph{Crack measurement accuracy}
We evaluate whether the constructed graph and associated crack mask preserve the quantitative crack measurements required for engineering analysis.

Crack-length accuracy is measured from the total Euclidean length of all graph edges:
\begin{equation}
    L(G)
    =
    \sum_{e\in E}
    \|\mathbf{p}^{e}_{2}-\mathbf{p}^{e}_{1}\|_2,
\end{equation}
where $\mathbf{p}^{e}_{1}$ and $\mathbf{p}^{e}_{2}$ are the endpoints of edge $e$.
For images with a non-empty reference graph, the relative length error is
\begin{equation}
    E_L
    =
    \frac{|L(G_p)-L(G_r)|}
    {L(G_r)}.
\end{equation}
The reported value is averaged over valid test images.

Width accuracy is evaluated by sampling points along the reference crack paths.
At each sample point, the ground-truth width is measured from the ground-truth crack mask along the local normal direction.
The sample point is then projected to the nearest location on the predicted graph, where the predicted width is measured from the predicted crack mask along the corresponding local normal.
If a valid predicted width cannot be recovered, the predicted width is set to zero so that missing predictions are penalized.
The relative width error is
\begin{equation}
    E_W
    =
    \frac{1}{K}
    \sum_{k=1}^{K}
    \frac{|w_{p,k}-w_{g,k}|}
    {\max(w_{g,k},\varepsilon)},
\end{equation}
where $K$ denotes the number of valid ground-truth width samples and $\varepsilon$ is a small constant for numerical stability.
Lower $E_L$ and $E_W$ indicate more accurate crack-length and width measurements.

\paragraph{Processing and storage efficiency}
Processing efficiency is evaluated for both individual stages and the complete graph-record generation process.
Graph-construction time measures the computation time required to convert the loaded model outputs into the vector graph before attribute materialization.
Geometric-statistics materialization time measures the computation of edge-level length and width attributes, whereas structural-statistics materialization time measures the assignment of node and edge identifiers, node degrees and types, connected-component information, and graph-level structural statistics.
These stage-wise timings exclude file I/O.
Complete record-generation time covers the overall post-inference process, from loading the required model outputs to serializing and writing the final graph record.

Storage efficiency is measured by the average serialized graph-record size in kilobytes per image.
Lower processing times and smaller record sizes indicate higher processing and storage efficiency.

\subsection{Implementation details}
\label{subsec:implementation}

\paragraph{Training and inference settings}
We use VMamba-S~\cite{liu2024vmamba} as the backbone, initialized from the official ImageNet-1K-pretrained weights.
The network takes $400\times400$ images as input and is trained using AdamW with $\beta_1=0.9$, $\beta_2=0.999$, an initial learning rate of $6\times10^{-5}$, and a weight decay of $0.01$.
The learning rate follows a polynomial decay schedule with a power of 1.0 after 1,500 warm-up iterations, and training is performed for 160,000 iterations with a batch size of 8.
Random horizontal flipping, vertical flipping, and rotation are used for data augmentation.
Network training and inference are performed on an NVIDIA A100 GPU.

At inference, the predicted crack and skeleton masks are binarized using a threshold of 0.5.
Structural-node candidates are extracted after non-maximum suppression using a confidence threshold of $\tau_v=0.1$ and are associated with the predicted skeleton using a maximum snapping distance of $d_{\mathrm{snap}}=10$ pixels.
The sensitivity of the constructed graph to $\tau_v$ and $d_{\mathrm{snap}}$ is examined separately in Sec.~\ref{subsubsec:controlled_simplification}.

\paragraph{Evaluation and record-generation settings}
For Chamfer-distance and width evaluation, crack paths are uniformly sampled at 1-pixel arc-length intervals.
CTS is computed with a buffer radius of 10 pixels, an overlap threshold of 0.5, and 8-neighbor connectivity.
The same 1-pixel path-sampling interval is used when materializing width attributes in the graph records.
The resulting graph records are serialized in JSON format.

All post-inference processing-efficiency measurements are performed on a 12th Gen Intel(R) Core(TM) i9-12900KS CPU without GPU acceleration, and the reported times are averaged over the test images.

\subsection{Experimental results and analysis}

\paragraph{Baselines}
To provide a comprehensive comparison, we select baselines covering the main methodological categories reviewed in Sec.~\ref{sec:related}: crack segmentation, learned centerline/skeleton prediction, and explicit skeletal-graph construction. 
The first category includes U-Net~\cite{ronneberger2015u}, DeepLabV3+~\cite{chen2018encoder}, Swin-Tiny~\cite{liu2021swin}, and DeepCrack~\cite{zou2019deepcrack}, covering widely used CNN-based, Transformer-based, and crack-specific segmentation methods, together with VMamba~\cite{liu2024vmamba} as a backbone-controlled baseline.
For these methods, the predicted crack mask is skeletonized into a one-pixel-wide skeleton and subsequently converted into a dense skeletal graph for graph-level evaluation.
The second group contains methods that learn the medial crack structure.
Chen et al.~\cite{chen2024multitask} jointly predict a crack mask and a centerline mask, forming the \emph{Mask + centerline prediction} baseline.
For a controlled comparison, we reimplement this baseline using the same VMamba backbone and raster-prediction architecture as our framework, while removing the structural-node branch.
Cai et al.~\cite{cai2026end} first predict a crack mask and then employ a dedicated skeleton-prediction network, forming the \emph{Learned skeletonization} baseline.
We therefore use the same VMamba crack-mask predictor as ours in the first stage and reproduce the skeleton U-Net described in their work for the second stage.
For both baselines, the predicted centerline or skeleton mask is further skeletonized into a one-pixel-wide skeleton and converted into the same dense skeletal-graph representation used for evaluation.
This controlled setup keeps the upstream crack prediction comparable while preserving how each method obtains its medial crack structure.
The third group is represented by the \emph{Euclidean graph descriptor} of Strini and Schiavi~\cite{strini2022euclidean}, which explicitly constructs a dense skeletal graph from a crack mask. 
For this baseline, we use the crack masks predicted by our model and reproduce its mask-to-skeleton and Euclidean-graph construction procedure following the original method.

\begin{table}[t]
\centering
\caption{
Main comparison on CrackSeg9k for compact vectorized skeletal-graph construction.
Crack IoU is reported in percent, and node counts are reported as the average predicted/reference nodes per image.
Higher values are better for Crack IoU and CTS, while lower values are better for $D_N$, Chamfer distance, and the relative length and width errors.
The best and second-best numerical results are shown in bold and underlined, respectively, except for node counts, which are reported as a descriptive measure of graph complexity.
}
\label{tab:main_vector_mapping}
\setlength{\tabcolsep}{4pt}
\renewcommand{\arraystretch}{1.12}
\resizebox{\textwidth}{!}{%
\begin{tabular}{llccccccc}
\toprule
Method
& Backbone
& \makecell{Crack\\IoU (\%) $\uparrow$}
& \makecell{Nodes\\(Pred./Ref.)}
& $D_N \downarrow$
& \makecell{Chamfer\\distance $\downarrow$}
& \makecell{Rel. length\\error $\downarrow$}
& \makecell{Rel. width\\error $\downarrow$}
& CTS $\uparrow$ \\
\midrule
\multirow{5}{*}{Segmentation-only}
& U-Net & 47.55 & 502.19/26.45 & 17.99 & 32.40 & 0.896 & 1.495 & 0.808 \\
& DeepLabV3+ & 50.65 & 452.18/26.45 & 16.10 & 20.02 & 0.759 & 1.365 & 0.882 \\
& Swin-Tiny & 50.88 & 476.26/26.45 & 17.01 & 15.38 & 0.722 & 1.425 & 0.903 \\
& DeepCrack & 52.54 & 348.14/26.45 & \underline{12.18} & 23.21 & 0.522 & 0.617 & 0.836 \\
& VMamba & \underline{65.10} & 399.75/26.45 & 14.11 & 15.00 & 0.388 & 0.581 & 0.928 \\
\midrule
Mask + centerline prediction~\cite{chen2024multitask} & VMamba & \textbf{65.26} & 394.97/26.45 & 13.94 & \underline{5.72} & \underline{0.269} & 0.596 & \textbf{0.954} \\
Learned skeletonization~\cite{cai2026end} & VMamba & -- & 397.65/26.45 & 14.03 & 13.38 & 0.355 & \underline{0.574} & 0.930 \\
Euclidean graph descriptor~\cite{strini2022euclidean} & VMamba & -- & 398.02/26.45 & 14.05 & 12.86 & 0.346 & 0.585 & 0.930 \\
\midrule
\textbf{Ours} & VMamba & 64.93 & 28.51/26.45 & \textbf{0.241} & \textbf{5.49} & \textbf{0.197} & \textbf{0.438} & \underline{0.946} \\
\bottomrule
\end{tabular}%
}
\end{table}

As shown in Table~\ref{tab:main_vector_mapping}, the proposed method produces substantially more compact graphs than all competing pipelines while achieving the best geometric and crack-measurement accuracy.
It retains only 28.51 nodes per image, close to the reference average of 26.45, compared with approximately 395--400 nodes for the dense mask- and skeleton-derived baselines.
Relative to the mask + centerline baseline, this corresponds to a 92.8\% reduction in average node count, while $D_N$ decreases from 13.94 to 0.241.
Despite this substantial reduction in graph complexity, the proposed method achieves the lowest Chamfer distance of 5.49 and the lowest relative length and width errors of 0.197 and 0.438, respectively, compared with the next-best results of 5.72, 0.269, and 0.574.
Its CTS of 0.946 remains close to the highest value of 0.954, indicating that the compact graph also preserves strong topological fidelity.
The Crack IoU of 64.93\% is comparable to the segmentation-only VMamba result of 65.10\% and the mask + centerline result of 65.26\%. 

These results indicate that the substantial reduction in node count does not come at the expense of graph quality. Instead, the resulting compact graphs achieve lower geometric and crack-measurement errors. A possible explanation is that dense graphs derived directly from predicted skeletons retain local pixel-level irregularities introduced during segmentation and skeletonization. In contrast, the proposed method preserves only a sparse set of structurally important locations learned from image cues, thereby suppressing small-scale skeleton jitter and redundant local variations. Such irregularities can otherwise accumulate along graph paths and bias crack-length estimation, or perturb local geometric directions used for width measurement.

Overall, these results show that the proposed learning-based framework substantially reduces redundant intermediate nodes while preserving crack geometry and topology and improving the accuracy of derived crack measurements. 
This supports the shift from dense or heuristically simplified skeletal graphs toward learned compact graph vectorization.

\begin{figure}[!htp]
    \centering
    \includegraphics[width=1.0\linewidth]{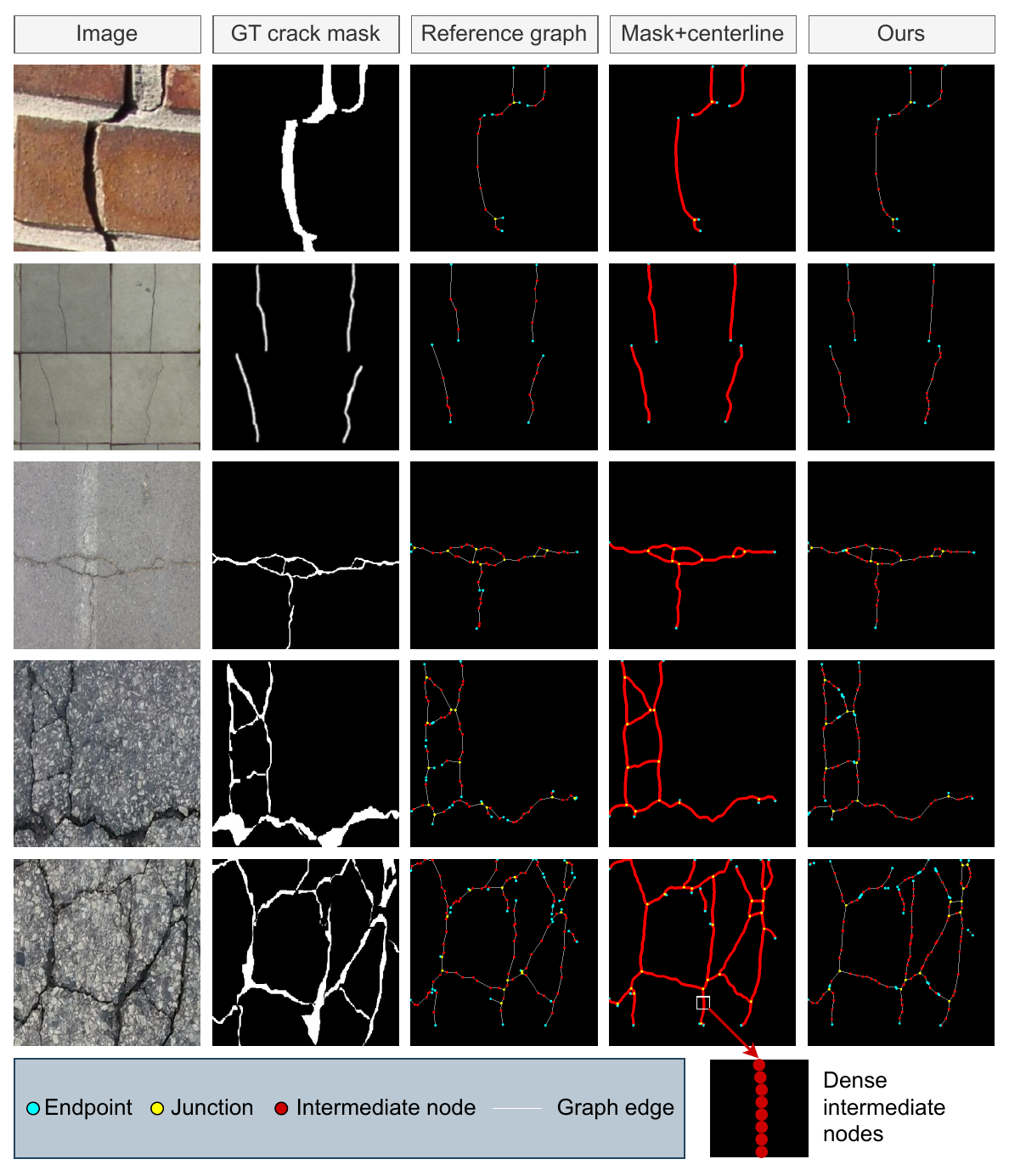}
    \caption{
    Qualitative comparison of compact crack-graph construction.
    The reference graphs contain topology anchors and a sparse set of intermediate structural nodes, whereas the mask + centerline baseline retains dense intermediate nodes along the crack paths.
    The proposed method produces similarly sparse representations while preserving the major crack-path geometry, endpoints, and junction structure across linear, curved, branched, and multi-component examples.
    Blue circles denote endpoints, yellow diamonds denote junctions, and red circles denote intermediate structural nodes.
    }
    \label{fig:qualitative_comparison}
\end{figure}

The qualitative examples in Fig.~\ref{fig:qualitative_comparison} show that the proposed learning-based framework maintains consistent behavior across diverse surface types, including masonry walls, ceramic building facades, urban road surfaces, and campus pavements, as well as crack patterns ranging from simple linear cracks to branched and web-like structures.
Across these examples, the proposed method consistently produces graphs close to the reference graphs in terms of node sparsity, overall path geometry, and topological structure.
In contrast, the mask + centerline baseline follows the crack geometry but retains densely distributed intermediate nodes along the skeleton.

\begin{table}[t]
\centering
\caption{
Processing and storage efficiency of graph-record generation.
Processing times are reported in milliseconds per image and graph-record size in kilobytes per image.
Lower values are better for all measures.
The best and second-best values are shown in bold and underlined, respectively.
For Ours, the values in parentheses indicate the reduction relative to the best competing result in each column.
}
\label{tab:runtime_measurement}
\small
\setlength{\tabcolsep}{3.5pt}
\resizebox{\textwidth}{!}{%
\begin{tabular}{llccccc}
\toprule
Method family & Backbone
& \makecell{Graph\\construction\\(ms/img)}
& \makecell{Geometric-statistics\\materialization\\(ms/img)}
& \makecell{Structural-statistics\\materialization\\(ms/img)}
& \makecell{Complete record\\generation\\(ms/img)}
& \makecell{Graph record size\\(KB/img)} \\
\midrule

Segmentation-only
& VMamba
& 4.452
& 15.932
& 0.852
& 25.684
& 163.66 \\

\midrule

Euclidean graph descriptor \cite{strini2022euclidean}
& VMamba
& 7.554
& 15.987
& 0.929
& 28.960
& 165.34 \\

Mask + centerline prediction \cite{chen2024multitask}
& VMamba
& 3.836
& \underline{14.558}
& \underline{0.840}
& \underline{23.764}
& \underline{161.42} \\

Learned skeletonization \cite{cai2026end}
& VMamba
& \underline{3.782}
& 15.569
& 0.866
& 25.073
& 162.54 \\

\midrule

Ours
& VMamba
& \makecell{\textbf{3.218}\\\gain{$-$14.9\%}}
& \makecell{\textbf{10.321}\\\gain{$-$29.1\%}}
& \makecell{\textbf{0.058}\\\gain{$-$93.1\%}}
& \makecell{\textbf{14.400}\\\gain{$-$39.4\%}}
& \makecell{\textbf{13.17}\\\gain{$-$91.8\%}} \\

\bottomrule
\end{tabular}
}
\end{table}

Table~\ref{tab:runtime_measurement} further shows that the reduction in graph complexity translates into substantial savings in downstream processing and storage. 
The proposed method achieves the best efficiency across all five measures. The most pronounced gain is in storage: the proposed graph records require only 13.17~KB/image, compared with 161.42~KB/image for the best competing method, corresponding to a 91.8\% reduction. 
Graph construction is also more efficient, decreasing from the best competing result of 3.782 to 3.218~ms/image, a reduction of 14.9\%. More substantial gains are observed during subsequent attribute materialization. Geometric-statistics materialization decreases from 14.558 to 10.321~ms/image, corresponding to a 29.1\% reduction, while structural-statistics materialization decreases from 0.840 to only 0.058~ms/image, yielding a 93.1\% reduction. 
Consequently, complete record-generation time is reduced from 23.764 to 14.400~ms/image, an overall reduction of 39.4\%. 
These results demonstrate that the compact graphs produced by the proposed learning-based framework provide benefits beyond representation compactness: they consistently reduce the computational cost of graph construction and downstream attribute materialization, while substantially lowering the persistent-storage requirements of graph-based crack analysis.

Taken together, the main comparison supports the intended role of learned structural-node prediction: it produces a graph whose complexity is close to the compact reference representation while retaining strong geometric and topological fidelity and improving crack-length and width measurements. 
Importantly, this compactness also translates directly into practical efficiency, with the resulting compact graph record achieving the lowest graph-construction time, attribute-materialization cost, complete record-generation time, and storage requirement among all compared methods. 
The following ablation studies further examine the choice of structural-node predictor and whether the proposed vectorized graph construction reduces dependence on geometry-based simplification and its manually selected parameters.

Overall, these results show that the proposed learning-based framework provides an effective and computationally efficient route to compact crack skeletal-graph vectorization while preserving the information required for downstream engineering analysis.

\subsection{Ablation studies}

The ablation studies examine three aspects of the proposed formulation: the choice of structural-node predictor, the effect of skeleton quality on geometry-based simplification, and the parameter sensitivity of learned-node-guided graph construction relative to conventional geometric simplification.

\subsubsection{Effect of structural-node prediction strategy}
\label{subsubsec:node_prediction_ablation}

A central design choice of the proposed framework is to replace geometry-based intermediate-node selection with learned structural-node localization, implemented as direct heatmap regression.
This ablation examines whether the effectiveness of this learned structural abstraction depends on a complex generative predictor or can be realized with a lightweight regression head.
Recent polygonal vectorization methods in remote sensing, including LDPoly~\cite{jiao2025ldpoly} and ACPV-Net~\cite{jiao2026acpvnet}, use latent diffusion to reconstruct polygon-vertex heatmaps and report clear advantages over direct discriminative prediction.
We therefore compare our lightweight predictor with a latent-diffusion variant adapted to the same structural-node target.
To isolate the contribution of the diffusion process itself, we additionally include a latent U-Net variant that performs direct regression in the same latent space without iterative denoising.
All variants are integrated into the same graph-construction procedure.

For a comprehensive evaluation, we assess the variants from three perspectives.
First, computational complexity and efficiency are measured by the parameter count of the structural-node heatmap predictor and inference speed (FPS).
Second, structural-node prediction is evaluated using Node F1 and localization error.
Predicted and reference nodes are matched one-to-one within a 5-pixel Euclidean-distance tolerance; Node F1 is computed from the resulting matched and unmatched nodes, while localization error is the mean distance between matched pairs.
Because intermediate structural nodes determine the retained geometric detail along crack paths, we additionally report intermediate-node recall, defined as the fraction of reference degree-two intermediate nodes that are successfully matched.
Third, the quality of the constructed graphs is evaluated using $D_N$, Chamfer distance, relative length and width errors, and CTS, following the definitions in Sec.~\ref{subsec:evaluation_metrics}.

\begin{table}[t]
\centering
\caption{
Ablation of structural-node prediction strategies on CrackSeg9k.
Higher values are better for FPS, Node F1, intermediate-node recall, and CTS; lower values are better for the other metrics.
The best and second-best results are shown in bold and underlined, respectively.
}
\label{tab:node_predictor_ablation}
\setlength{\tabcolsep}{3pt}
\renewcommand{\arraystretch}{1.12}

\resizebox{\textwidth}{!}{%
\begin{tabular}{lcccccccccc}
\toprule

\multirow{2}{*}{\makecell[l]{Structural-node\\prediction strategy}}
& \multicolumn{2}{c}{Efficiency}
& \multicolumn{3}{c}{Node prediction}
& \multicolumn{5}{c}{Constructed graph} \\

\cmidrule(lr){2-3}
\cmidrule(lr){4-6}
\cmidrule(lr){7-11}

& \makecell{Prediction\\params (M) $\downarrow$}
& \makecell{FPS\\$\uparrow$}
& \makecell{Node\\F1 $\uparrow$}
& \makecell{Loc. error\\(px) $\downarrow$}
& \makecell{Int. node\\recall $\uparrow$}
& $D_N \downarrow$
& \makecell{Chamfer\\distance $\downarrow$}
& \makecell{Rel. length\\error $\downarrow$}
& \makecell{Rel. width\\error $\downarrow$}
& CTS $\uparrow$ \\

\midrule

\makecell[l]{Lightweight heatmap\\regression}
& \textbf{7.09}
& \textbf{29.80}
& \textbf{0.496}
& \textbf{2.39}
& \textbf{0.515}
& \underline{0.241}
& \underline{5.49}
& \textbf{0.197}
& \textbf{0.438}
& 0.946 \\

\makecell[l]{Latent U-Net\\regression}
& \underline{51.26}
& \underline{9.96}
& \underline{0.493}
& \underline{2.45}
& 0.484
& \textbf{0.213}
& \textbf{5.30}
& 0.292
& 0.541
& \textbf{0.955} \\

\makecell[l]{Latent diffusion}
& 70.30
& 0.84
& 0.490
& 2.53
& \underline{0.506}
& 0.274
& 5.78
& \underline{0.239}
& \underline{0.519}
& \underline{0.953} \\

\bottomrule
\end{tabular}%
}
\end{table}

As shown in Table~\ref{tab:node_predictor_ablation}, the lightweight heatmap predictor already provides accurate structural-node localization, achieving the highest Node F1 and intermediate-node recall and the lowest localization error, while requiring substantially fewer parameters and achieving much higher inference speed.

More importantly, latent diffusion provides no consistent advantage over its latent U-Net counterpart.
Although diffusion improves intermediate-node recall and reduces the relative length and width errors, it yields worse Node F1, localization error, $D_N$, and Chamfer distance, while CTS remains nearly unchanged.
The additional iterative generative process therefore brings only limited and mixed benefits for this task despite its substantial computational cost. 
This may be because crack structural nodes are associated with relatively explicit visual cues along crack skeletons, unlike polygon vertices in aerial imagery that must often be inferred under more heterogeneous appearance and contextual ambiguity.

Together, these results indicate that the effectiveness of the proposed learned structural abstraction does not depend on heavyweight generative modeling.
Direct heatmap regression is sufficient to provide the structural-node cues required for compact graph construction, and is therefore adopted in the final framework.

\subsubsection{Effect of skeleton quality on geometric simplification}
\label{subsubsec:skeleton_quality}

The reference-graph validation in Sec.~\ref{subsec:datasets} shows that anchor-preserving DP with $\epsilon=2$ removes most redundant nodes while introducing little geometric loss when applied to a skeleton derived from the ground-truth crack mask.
At inference time, however, geometric simplification must operate on a predicted skeleton whose geometry may already contain local prediction errors.
We therefore examine whether the same simplification procedure retains its high-fidelity behavior when the skeleton source changes.

To isolate this effect, we apply exactly the same anchor-preserving DP procedure with $\epsilon=2$ to the dense ground-truth skeletons and to the corresponding predicted skeletons from our model.
For both sources, endpoints and junctions are retained as topology anchors and DP is applied only to the degree-two interiors of anchor-bounded crack paths.
All resulting graphs are evaluated against the same dense ground-truth skeleton.
Width error is omitted because this experiment focuses specifically on skeleton geometry and graph simplification.

\begin{table}[t]
\centering
\caption{
Effect of skeleton quality on geometric simplification.
The same anchor-preserving DP procedure with $\epsilon=2$ is applied to ground-truth and predicted skeletons, and all fidelity measures are computed against the dense ground-truth skeleton.
}
\label{tab:skeleton_quality}

\setlength{\tabcolsep}{5pt}
\renewcommand{\arraystretch}{1.12}

\resizebox{\textwidth}{!}{%
\begin{tabular}{llcccc}
\toprule
\textbf{Skeleton source}
& \textbf{Graph construction}
& \makecell{Avg.\\nodes}
& \makecell{Chamfer to\\dense GT $\downarrow$}
& \makecell{Rel. length\\difference $\downarrow$}
& CTS $\uparrow$ \\
\midrule

Dense ground-truth skeleton
& No simplification
& 388.91 & - & - & - \\

Ground-truth skeleton
& DP ($\epsilon=2$)
& 26.45 & 0.45 & 0.055 & 1.000 \\

Predicted skeleton
& DP ($\epsilon=2$)
& 21.04 & 5.48 & 0.196 & 0.946 \\

\bottomrule
\end{tabular}
}
\end{table}

With the ground-truth skeleton, DP reduces the average node count from 388.91 to 26.45 while introducing only a 0.45-pixel Chamfer distance and a relative length difference of 0.055, with topology fully preserved.
Applying exactly the same simplification procedure to the predicted skeleton produces a similarly compact graph with 21.04 nodes, but the Chamfer distance increases to 5.48 and the relative length difference to 0.196, while CTS decreases to 0.946.
Thus, the high-fidelity simplification observed on the ground-truth skeleton does not transfer directly to predicted skeleton geometry.

This result reflects a fundamental limitation of purely geometry-based simplification: DP can reduce the number of points along the geometry it receives, but it cannot recover geometric information already distorted or missing in the predicted skeleton.
The next subsection therefore examines a separate limitation—the sensitivity of geometric simplification itself to the choice of $\epsilon$, in comparison with the parameter sensitivity of the proposed construction.

\subsubsection{Controlled graph simplification and parameter sensitivity}
\label{subsubsec:controlled_simplification}

We next compare learned intermediate-node selection with conventional geometric simplification under the same predicted skeleton.
We use the Douglas--Peucker (DP) algorithm~\cite{douglas1973algorithms} as a representative geometric simplification method, as it is a classical curve-simplification algorithm widely used for contour simplification~\cite{li2021deep}.
Both methods use the same skeleton-derived topology anchors and anchor-bounded crack paths and differ only in how degree-two intermediate nodes are retained.
DP determines the retained nodes through the geometric tolerance $\epsilon$, whereas the proposed construction uses learned structural-node predictions controlled by the confidence threshold $\tau_v$ and maximum snapping distance $d_{\mathrm{snap}}$.
This controlled setting isolates the effect of the intermediate-node selection mechanism.

For DP, we vary
\[
\epsilon\in\{1,2,3,4,5\}\ \text{pixels}.
\]
For the proposed construction, we vary
\[
\tau_v\in\{0.1,0.2,0.3,0.4,0.5\}
\]
with $d_{\mathrm{snap}}=10$ pixels, and
\[
d_{\mathrm{snap}}\in\{1,2,4,6,8,10\}\ \text{pixels}
\]
with $\tau_v=0.1$.
The sweeps focus on practical operating ranges that produce meaningful compact graphs rather than deliberately extreme parameter settings.
The compactness--fidelity trade-off is evaluated using $D_N$ together with Chamfer distance and relative width error.

\begin{figure}[!htp]
    \centering

    \begin{subfigure}[t]{0.485\textwidth}
        \centering
        \includegraphics[width=\linewidth]{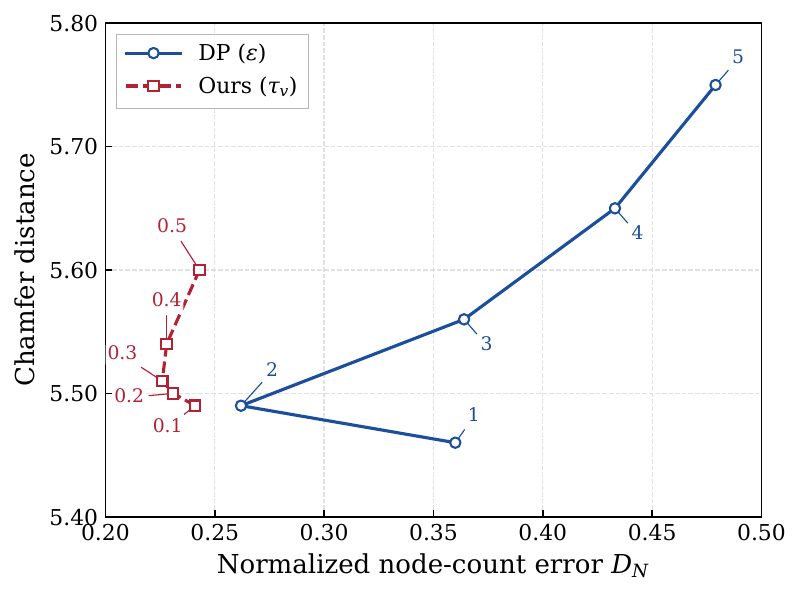}
        \caption{Confidence-threshold sensitivity: $D_N$ versus Chamfer distance.}
        \label{fig:sensitivity_tau_chamfer}
    \end{subfigure}
    \hfill
    \begin{subfigure}[t]{0.485\textwidth}
        \centering
        \includegraphics[width=\linewidth]{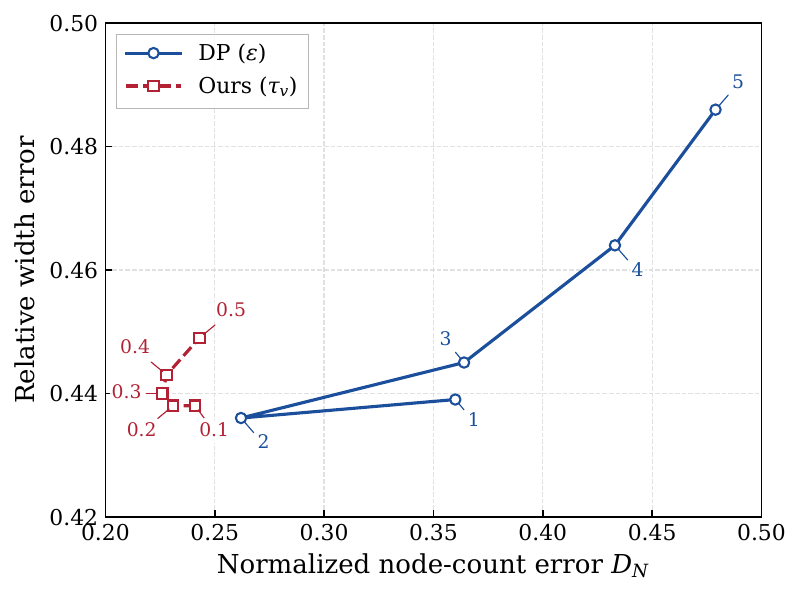}
        \caption{Confidence-threshold sensitivity: $D_N$ versus relative width error.}
        \label{fig:sensitivity_tau_width}
    \end{subfigure}

    \vspace{0.8em}

    \begin{subfigure}[t]{0.485\textwidth}
        \centering
        \includegraphics[width=\linewidth]{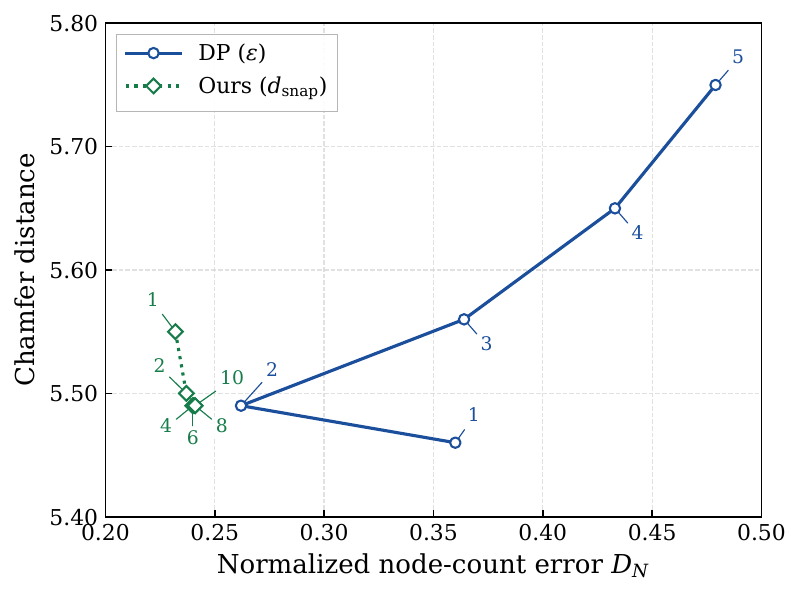}
        \caption{Snapping-distance sensitivity: $D_N$ versus Chamfer distance.}
        \label{fig:sensitivity_snap_chamfer}
    \end{subfigure}
    \hfill
    \begin{subfigure}[t]{0.485\textwidth}
        \centering
        \includegraphics[width=\linewidth]{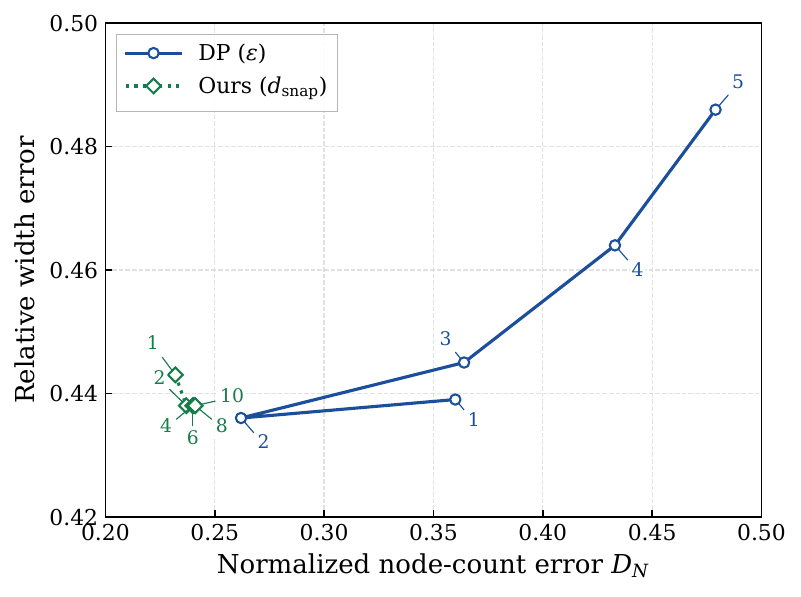}
        \caption{Snapping-distance sensitivity: $D_N$ versus relative width error.}
        \label{fig:sensitivity_snap_width}
    \end{subfigure}

    \caption{
    Parameter sensitivity and compactness--fidelity trade-offs under the same predicted skeleton.
    Panels (a) and (b) vary the node-confidence threshold $\tau_v$ with $d_{\mathrm{snap}}=10$ pixels, while panels (c) and (d) vary $d_{\mathrm{snap}}$ with $\tau_v=0.1$.
    The DP curve obtained by varying $\epsilon$ is repeated in all panels as the geometric-simplification baseline.
    Lower values on both axes indicate a graph whose complexity is closer to the reference while retaining higher geometric or measurement fidelity.
    }
    \label{fig:controlled_simplification_sensitivity}
\end{figure}

The DP curve in Fig.~\ref{fig:controlled_simplification_sensitivity} shows a pronounced dependence on the simplification tolerance.
At $\epsilon=1$, relatively high node-count error remains because more intermediate nodes are retained.
Increasing the tolerance to $\epsilon=2$ substantially reduces $D_N$ while maintaining low Chamfer distance and width error, giving the most favorable trade-off among the tested DP settings.
Further increases in $\epsilon$ progressively remove additional geometric detail, leading to simultaneous increases in node-count error, Chamfer distance, and relative width error.
The quality of the DP representation therefore depends strongly on selecting an appropriate simplification tolerance.

By comparison, varying $\tau_v$ from 0.1 to 0.5 keeps the proposed construction within a relatively compact region of the trade-off space.
Across this range, $D_N$ varies only modestly, while Chamfer distance and relative width error remain close to their best values, with only a moderate increase at the highest threshold.
The main setting $\tau_v=0.1$ therefore lies within a broad stable operating range rather than at an isolated optimum.

The construction shows little sensitivity to $d_{\mathrm{snap}}$ across the tested range.
Varying $d_{\mathrm{snap}}$ from 1 to 10 pixels results in only minor changes in $D_N$, Chamfer distance, and relative width error, with the operating points forming a tight cluster in the trade-off space.
This indicates that graph construction is largely insensitive to the node-to-skeleton association distance.

Taken together, the controlled comparison shows that the proposed method reduces the dependence of graph quality on a narrowly tuned geometric simplification tolerance.
DP directly controls which intermediate vertices are retained through $\epsilon$, and its graph quality degrades noticeably when $\epsilon$ moves away from a narrow optimal range.
In contrast, learned intermediate-node prediction remains stable over practical ranges of both confidence threshold and node-to-skeleton association distance.
These results support the central formulation of the paper: compact crack geometry can be determined primarily from learned structural evidence rather than from a hand-tuned geometric simplification rule.

\section{Engineering software applications}
\label{sec:engineering_software}

\begin{figure}[!t]
    \centering
    \begin{subfigure}[t]{0.48\textwidth}
        \centering
        \includegraphics[width=\linewidth]{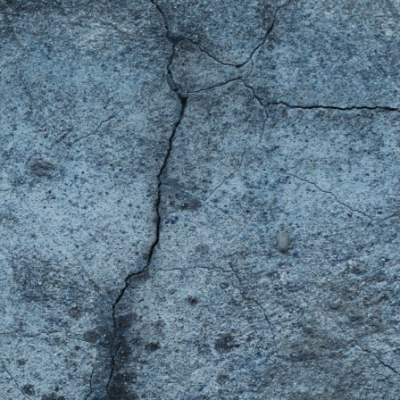}
        \caption{Crack image.}
        \label{fig:software_case_image}
    \end{subfigure}
    \hfill
    \begin{subfigure}[t]{0.48\textwidth}
        \centering
        \includegraphics[width=\linewidth]{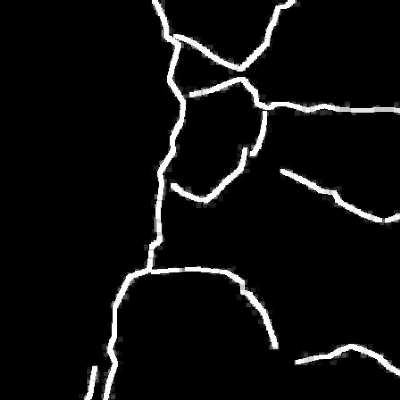}
        \caption{Corresponding ground-truth crack mask.}
        \label{fig:software_case_mask}
    \end{subfigure}
    \caption{Representative CrackSeg9k test sample used for the engineering-software demonstrations.}
    \label{fig:software_case_input}
\end{figure}

The preceding experiments evaluate the compactness, fidelity, and computational efficiency of the graphs produced by the proposed framework. This section further examines whether the enriched graph record can support engineering inspection and analysis within engineering software workflows. We use one CrackSeg9k test image and its corresponding ground-truth crack mask (Fig.~\ref{fig:software_case_input}) as a representative case. 
The predicted record is converted directly from JSON to two established engineering formats: Drawing Exchange Format (DXF) for AutoCAD and GeoPackage (GPKG) for QGIS. The conversions preserve the graph geometry and identifiers while materializing node-, edge-, and component-level attributes for native inspection and querying in the target software.

\subsection{AutoCAD-based inspection}
\label{subsec:autocad_application}

\begin{figure}[!tp]
    \centering
    \includegraphics[
        width=0.98\textwidth,
        trim=75mm 1mm 75mm 1mm,
        clip
    ]{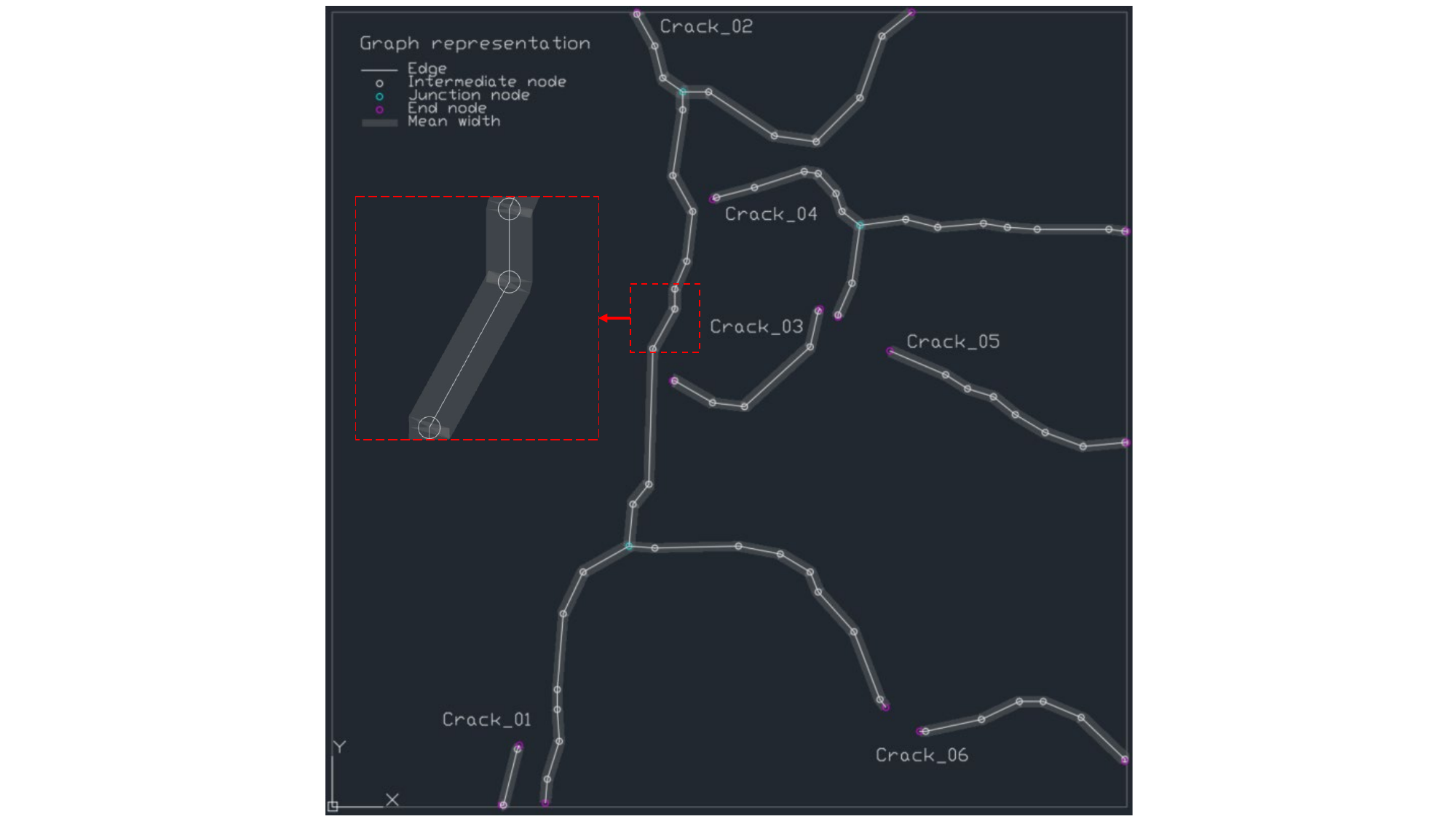}

    \caption{AutoCAD visualization of the proposed compact graph record.}
    \label{fig:cad_graph_comparison_ours}
\end{figure}

\begin{figure}[!tp]
    \centering
    \includegraphics[
        width=0.98\textwidth,
        trim=75mm 1mm 75mm 1mm,
        clip
    ]{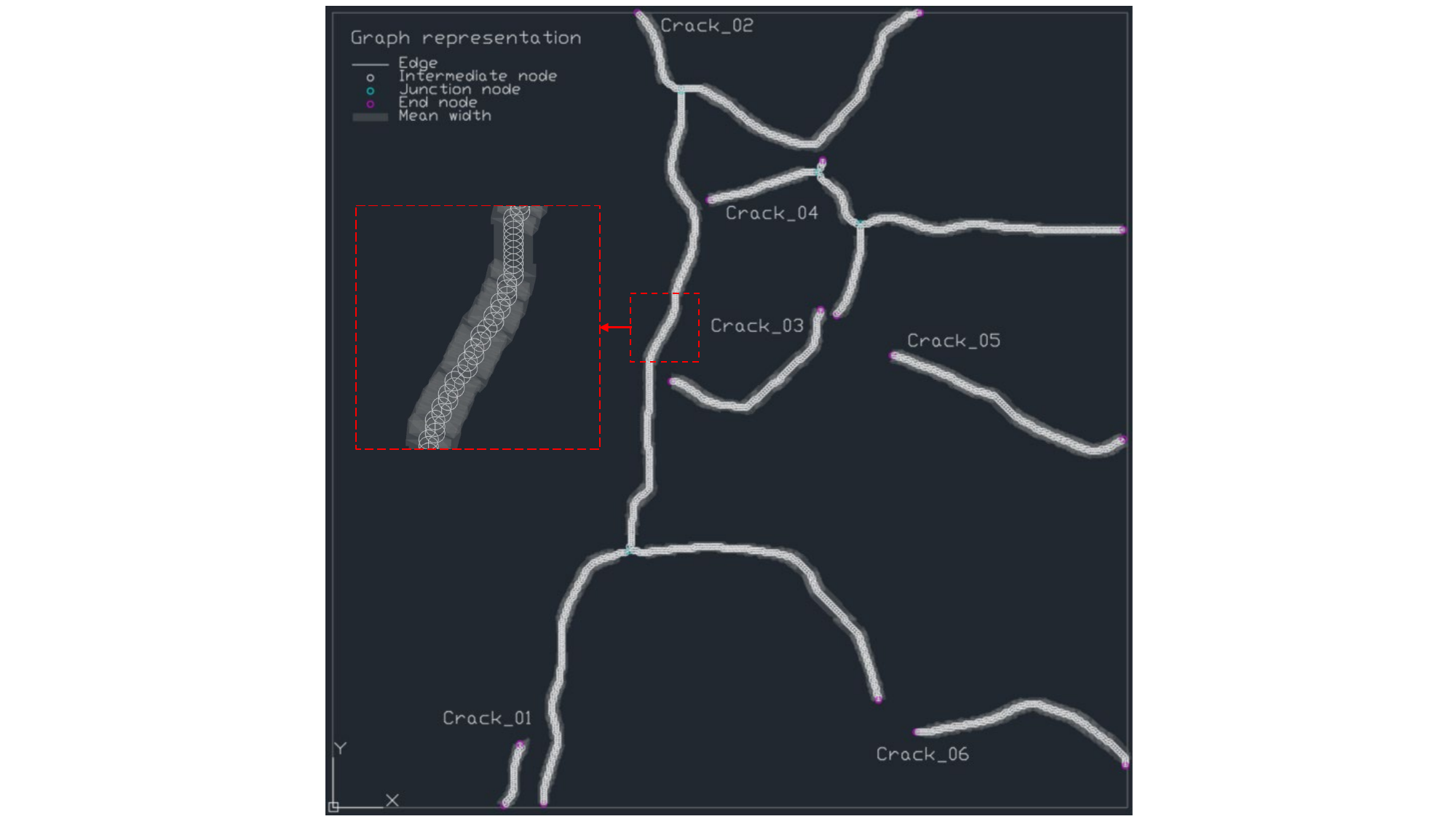}

    \caption{AutoCAD visualization of the dense graph record derived from Mask + centerline prediction~\cite{chen2024multitask}.}
    \label{fig:cad_graph_comparison_dense}
\end{figure}

The compact graph record can be transferred directly to AutoCAD while preserving its graph geometry, connectivity, and width-related attributes.
Figs.~\ref{fig:cad_graph_comparison_ours} and~\ref{fig:cad_graph_comparison_dense} compare the resulting CAD visualization with that of the dense graph derived from the mask-and-centerline prediction baseline~\cite{chen2024multitask}.
Both records describe the same six connected crack components. 
Crack paths are represented by white edges; degree-two intermediate nodes, junctions, and endpoints are shown as white, blue, and magenta circles, respectively. A semi-transparent gray band centered on each edge uses the corresponding mean width to approximate the crack footprint. 
This rendering combines the explicit node--edge structure with the width information derived from the crack mask.

The visual difference in representation complexity is substantial. The proposed record contains 83 nodes and 77 edges, whereas the dense record contains 1,325 nodes and 1,319 edges, reducing the numbers of nodes and edges by 93.7\% and 94.2\%, respectively, for this case. Its JSON record occupies 43.7~kB, compared with 559.2~kB for the dense graph, corresponding to a 92.2\% storage reduction. 
The enlarged views in 
Figs.~\ref{fig:cad_graph_comparison_ours} and~\ref{fig:cad_graph_comparison_dense} show that the compact graph represents the locally curved crack chain with only a few nodes and edges, whereas the dense graph retains densely sampled nodes and consequently many more edges.
Consequently, the compact record produces a cleaner drawing and substantially fewer CAD entities for subsequent selection, editing, and attribute operations.

\begin{figure}[!tp]
    \centering

    \begin{subfigure}[t]{0.76\textwidth}
        \centering
        \includegraphics[
            width=\linewidth,
            trim=40mm 3mm 40mm 3mm,
            clip
        ]{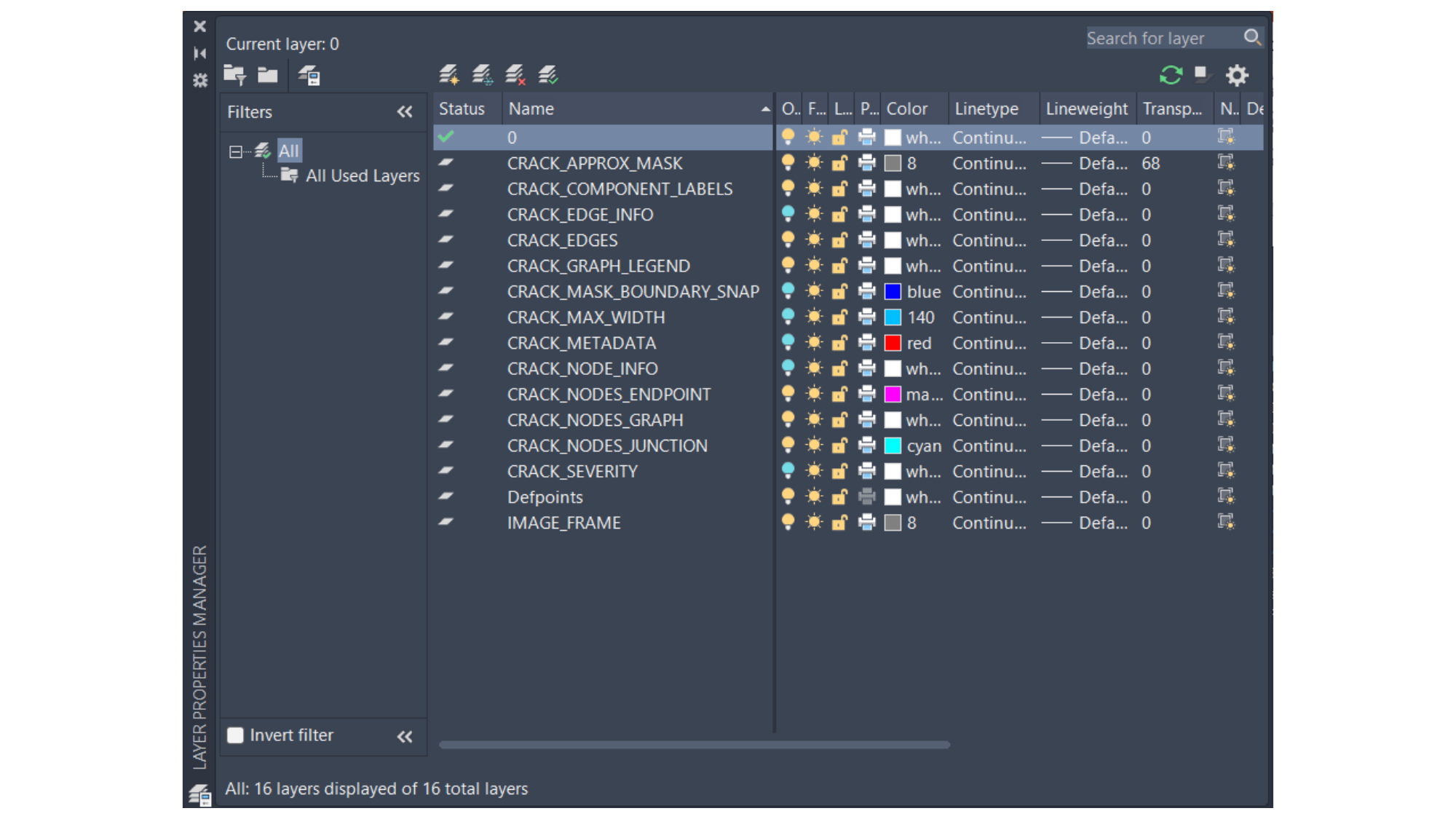}
        \caption{Layer-based organization of graph geometry and optional visualization overlays.}
        \label{fig:cad_layer_properties}
    \end{subfigure}


    \begin{subfigure}[t]{0.75\textwidth}
        \centering
        \includegraphics[
            width=\linewidth,
            trim=75mm 2mm 75mm 3mm,
            clip
        ]{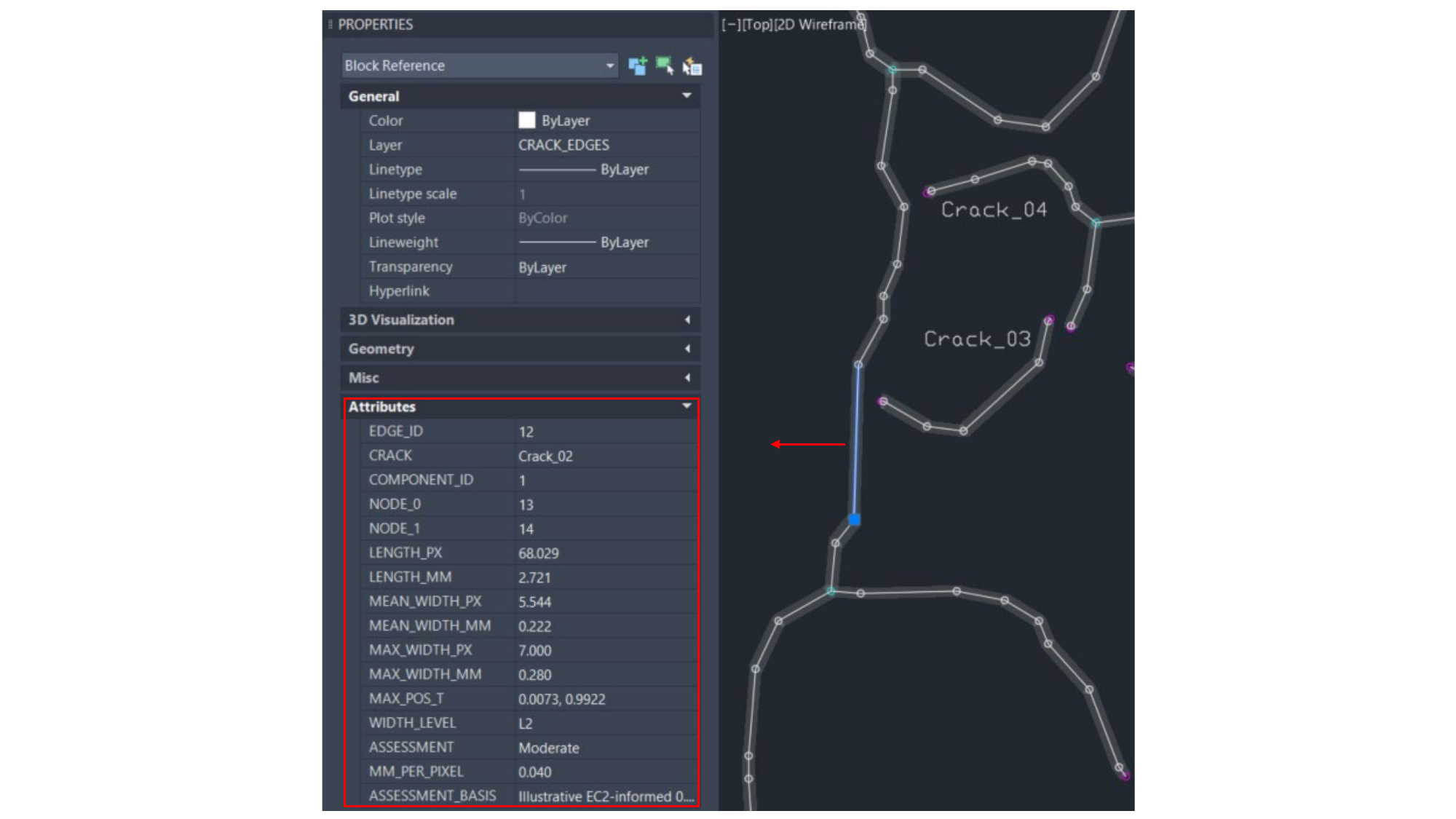}
        \caption{Native inspection of the attributes attached to a selected edge object.}
        \label{fig:cad_edge_attributes}
    \end{subfigure}

    \caption{Layer control and object-level attribute inspection in AutoCAD.}
    \label{fig:cad_layers_attributes}
\end{figure}

The structured organization of the compact graph record enables direct layer-based management of graph geometry and optional visualization overlays in AutoCAD.
During JSON-to-DXF conversion, these elements are mapped to semantically named layers, as illustrated in Fig.~\ref{fig:cad_layers_attributes}(a).
Separate layers store the base graph edges, intermediate/junction nodes, endpoints, component labels, mean-width approximation, maximum-width markers, severity overlays, metadata, and detailed labels. 
These layers can be independently toggled, allowing inspectors to maintain a clean structural view during routine inspection and enable task-specific annotations only when detailed verification is needed.

The edge- and component-level attributes stored in the compact graph record can also be inspected natively in AutoCAD.
Each crack edge is additionally stored as a CAD block object. Selecting an edge displays its native attributes in the AutoCAD Properties panel, as shown in Fig.~\ref{fig:cad_layers_attributes}(b). The attributes include the edge and connected-node identifiers, crack-component identifier, length in pixels and nominal metric units, mean and maximum widths, relative locations of maximum-width samples, width class, nominal image scale, and assessment basis. 
Component-level objects similarly provide aggregate quantities such as node and edge counts, junction count, total length, and maximum width. The record can therefore be inspected at edge and connected-component levels without returning to the original mask and rerunning geometric post-processing.

\begin{figure}[!tp]
    \centering
    \includegraphics[width=0.98\textwidth, trim=75mm 0mm 75mm 0mm, clip]{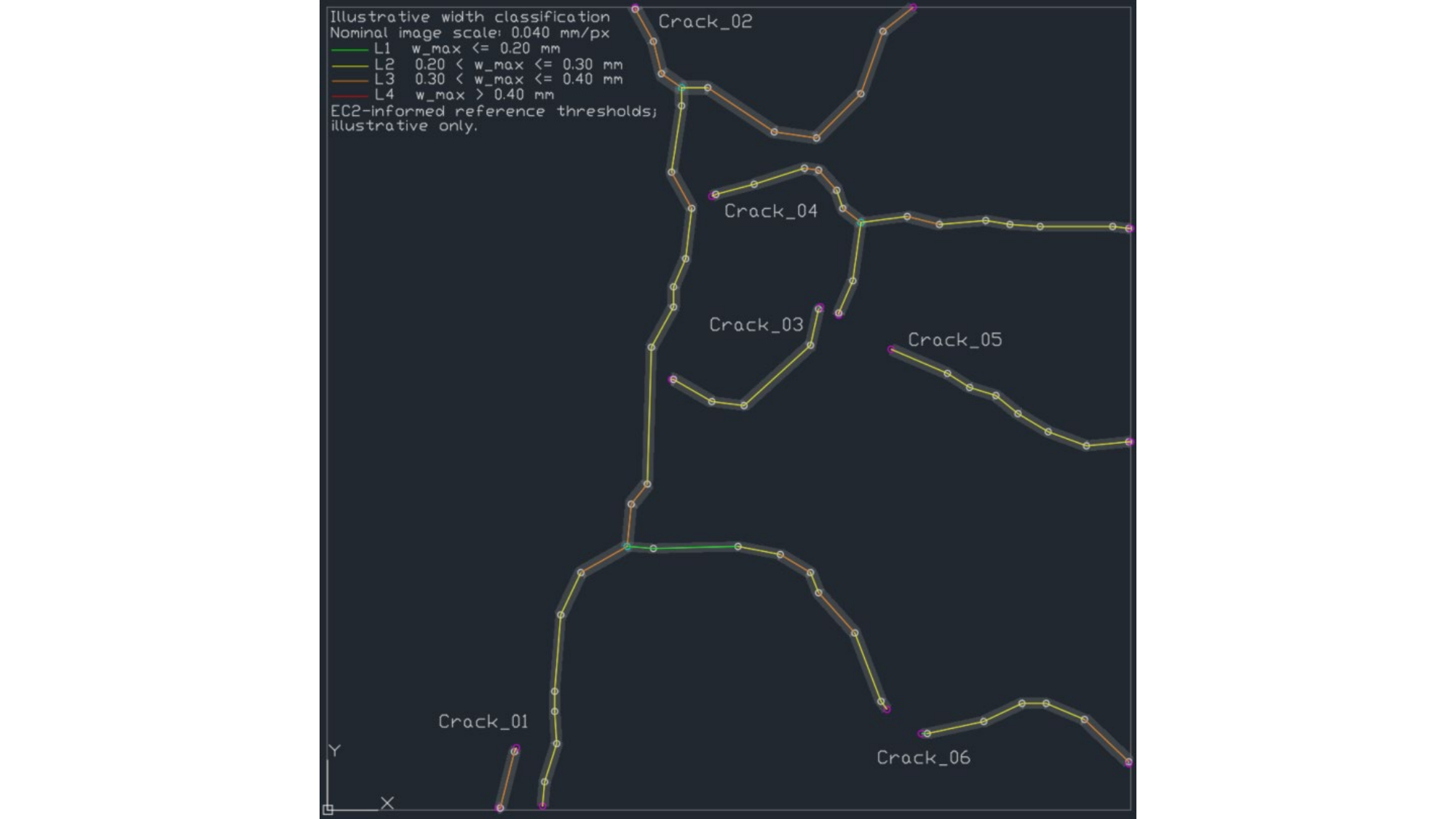}
    \caption{Illustrative width-class visualization in AutoCAD. Edge colors encode classes derived from the edge maximum width using a nominal scale of \(0.040~\mathrm{mm\,pixel^{-1}}\) and EC2-informed reference values. The classes demonstrate attribute-driven visualization and do not constitute an EC2 compliance assessment.}
    \label{fig:cad_severity}
\end{figure}

The stored edge-level width attributes further support attribute-driven classification and visualization in AutoCAD.
Fig.~\ref{fig:cad_severity} demonstrates this capability using an illustrative width-based classification.
Because CrackSeg9k does not provide physical image calibration, a nominal conversion factor of \(0.040~\mathrm{mm\,pixel^{-1}}\) is used solely to demonstrate the software workflow. Edge-level maximum widths are grouped using reference values of 0.2, 0.3, and 0.4~mm informed by the crack-control provisions of Eurocode~2~\cite{en1992_1_1}. These values define visualization-oriented classes in this demonstration. 
In a calibrated field inspection, the nominal conversion would be replaced by the measured image scale, and the applicable assessment criteria could then be used to generate engineering severity maps.

\subsection{QGIS-based querying}
\label{subsec:qgis_application}

\begin{figure}[!tp]
    \centering

    \begin{subfigure}[t]{0.98\textwidth}
        \centering
        \includegraphics[
            width=\linewidth,
            trim=35mm 10mm 35mm 10mm,
            clip
        ]{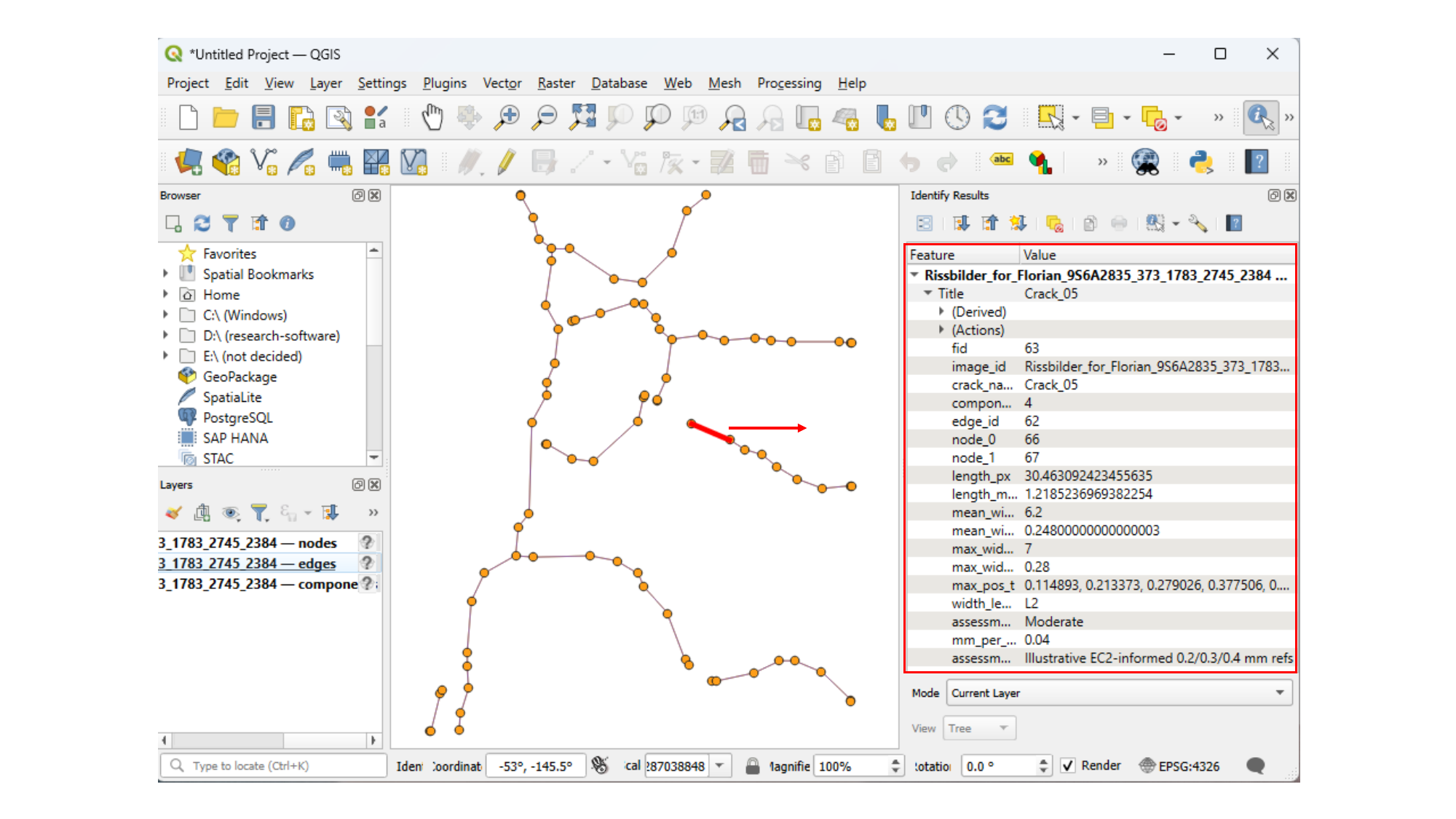}
        \caption{Interactive inspection of a selected edge and its structured attributes.}
        \label{fig:qgis_edge_attributes}
    \end{subfigure}


    \begin{subfigure}[t]{0.98\textwidth}
        \centering
        \includegraphics[
            width=\linewidth,
            trim=35mm 10mm 35mm 10mm,
            clip
        ]{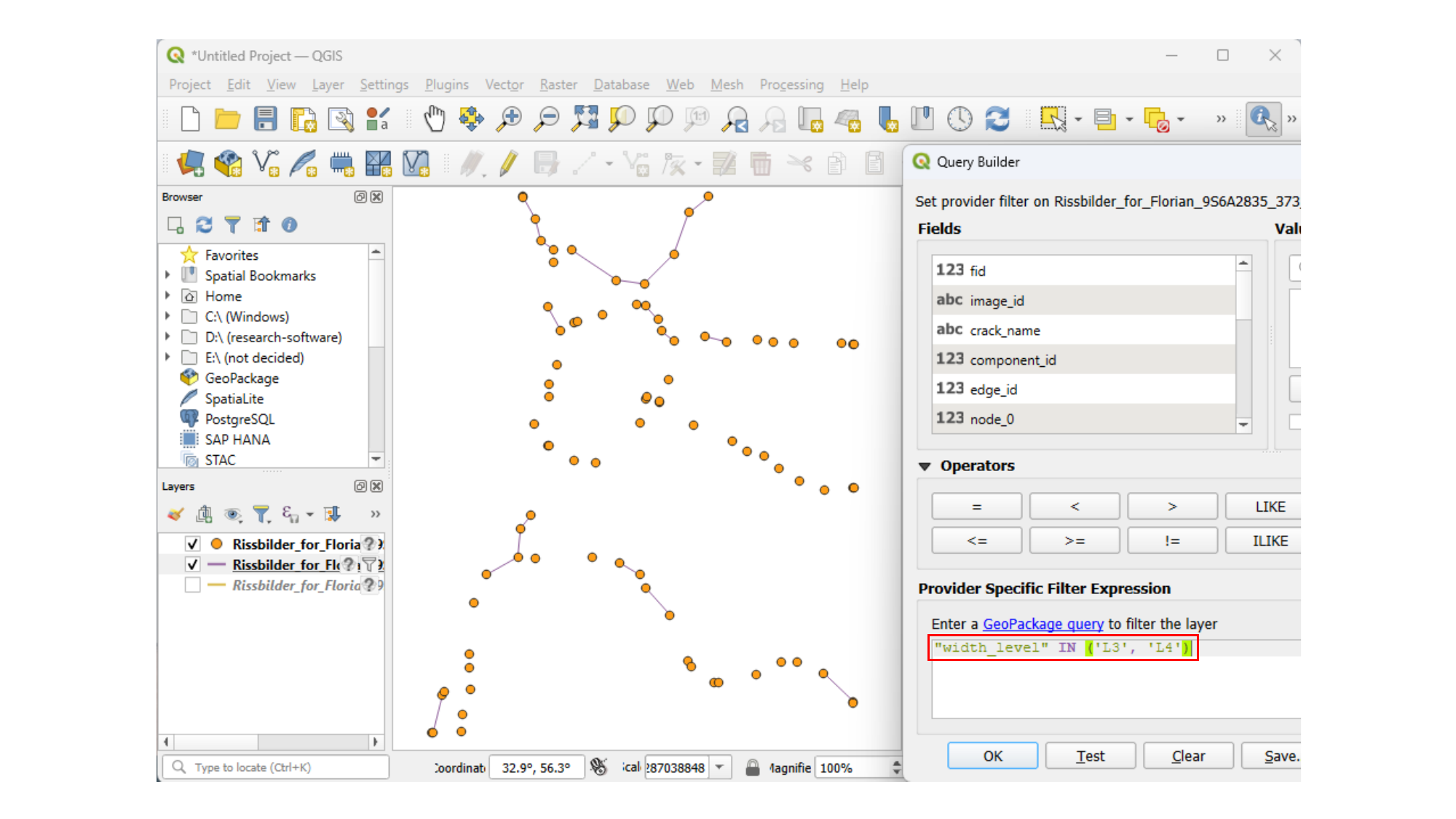}
        \caption{Provider-side filtering of edges with \texttt{width\_level} equal to L3 or L4.}
        \label{fig:qgis_edge_filter}
    \end{subfigure}

    \caption{Object-level attribute inspection and attribute-based filtering of the graph record in QGIS.}
    \label{fig:qgis_operations}
\end{figure}

The same enriched graph record also supports direct object-level querying in QGIS after lightweight format conversion.
It is exported as a single GeoPackage containing three vector layers: edges as LineString features, nodes as Point features, and connected crack components as MultiLineString features. The conversion retains the same identifiers and measurements used in the CAD record. 
As shown in Fig.~\ref{fig:qgis_operations}(a), selecting an edge with the Identify Features tool directly displays its associated structured attributes, such as the component and endpoint-node identifiers, length and width attributes in both pixel and metric units, and the width-assessment level.
The graph is therefore exposed as a set of queryable vector objects rather than as an undifferentiated raster foreground.

The structured fields retained in the graph record also support direct database-style querying. Fig.~\ref{fig:qgis_operations}(b) applies the provider expression \texttt{"width\_level" IN ('L3', 'L4')}, restricting the edge layer to segments assigned to the two highest illustrative width classes.
Analogous expressions can select specific crack components and filter edges by identifiers or geometric attributes.
Such filtering can support the prioritization of candidate regions for review and the generation of inspection maps without regenerating the underlying graph.
The present GeoPackage uses a local image-derived coordinate system because CrackSeg9k is not georeferenced. For field deployment, image-to-world registration could place the same vector objects in an asset or geographic coordinate reference system, enabling spatial overlay with road, bridge, or other infrastructure asset layers and facilitating integration with inspection-management systems.

Taken together, the AutoCAD and QGIS demonstrations show that the enriched graph record can be readily transferred to professional engineering software while retaining its structured information. Its compact geometry, explicit connectivity, and persistent identifiers support native CAD inspection, while its structured attributes enable direct GIS querying and filtering.

More broadly, explicit node, edge, and component identifiers provide well-defined correspondence units for longitudinal crack monitoring, consistent with graph-based temporal crack matching~\cite{zhou2025graph}.
The structured graph record can support crack selection, correlation, and archiving~\cite{strini2022euclidean}, while georeferenced vector export offers a pathway toward GIS-based infrastructure inspection workflows~\cite{lopez2026uav}.
These capabilities also motivate future integration with BIM, digital-twin, and asset-management systems, which would require explicit spatial registration, persistent asset identifiers, and field-calibrated measurements.

\section{Discussion and limitations}
\label{sec:discussion}

The above experimental results and software applications indicate that the proposed framework offers value beyond graph compactness by providing a practical link between crack masks and structured engineering information.
However, the current framework also has several methodological limitations.
Structural-node supervision is derived from compact reference graphs generated offline from ground-truth skeletons using a fixed Douglas--Peucker procedure.
Although the resulting reference graphs were verified to preserve the dense ground-truth geometry and topology with high fidelity, the learned structural abstraction still inherits the geometric simplification criterion imposed by this procedure.
Future work could explore structural-node annotations manually created or verified by domain experts, as well as weakly supervised strategies that reduce the reliance on precise structural-node annotations.
In addition, the proposed framework learns the intermediate structural nodes along crack paths, whereas graph connectivity and topology are recovered from the predicted skeleton.
Consequently, missing or spurious skeleton connections can propagate to the constructed graph and are not explicitly corrected by structural-node prediction.
Future work could improve skeletal connectivity through topology-aware network designs or loss functions that explicitly penalize missing or spurious connections.

Beyond these methodological considerations, practical deployment also requires calibration and asset-level information that is outside the image-space graph construction considered here.
The multi-source CrackSeg9k benchmark covers diverse surface types, imaging conditions, crack widths, and crack patterns, providing broad validation of the proposed framework under heterogeneous visual conditions.
However, the benchmark does not provide physical scale, georeferencing, or persistent asset identifiers.
When such information is available, the proposed framework can be extended through image calibration, spatial registration, and asset referencing to support physical-unit measurements, temporal crack monitoring, and integration with asset-management, BIM, and digital-twin systems.

\section{Conclusion}
\label{sec:conclusion}

This study addressed the gap between pixel-level crack segmentation and the structured information required for quantitative engineering analysis.
We developed a learning-based framework for compact crack skeletal-graph vectorization, in which structural-node localization is formulated as learned sparse-structure prediction and integrated with skeleton-derived topology.
The resulting graphs organize crack geometry, topology, and engineering measurements into persistent and directly queryable records for downstream use.
The main conclusions are summarized as follows:

\begin{itemize}

    \item
    \textbf{Compact skeletal graphs provide an effective intermediate information layer between crack segmentation and engineering analysis.}
    They transform raster crack predictions into explicit node--edge structures that retain geometric and topological information while supporting derived measurements such as crack length and width.

    \item
    \textbf{Learning-based structural abstraction provides an effective alternative to heuristic geometry-based intermediate-node selection.}
    The proposed learned construction remains comparatively stable across practical values of the node-confidence threshold and snapping distance, whereas Douglas--Peucker simplification shows a clear dependence on its geometric tolerance.

    \item
    \textbf{The proposed compact graphs substantially reduce graph complexity while preserving crack information and lowering downstream costs.}
    The method retains 28.51 nodes per image on average, corresponding to a 92.8\% reduction relative to the mask-and-centerline baseline, while achieving the lowest Chamfer distance and relative length and width errors and maintaining high topological fidelity.
    Complete record-generation time and serialized storage are further reduced by 39.4\% and 91.8\%, respectively, relative to the best competing results.

    \item
    \textbf{The enriched graph record can serve as a reusable engineering data object.}
    AutoCAD and QGIS demonstrations show that graph geometry, topology, identifiers, and measurements can be transferred to standard CAD and GIS formats for native inspection, visualization and querying.

\end{itemize}

Overall, the proposed framework advances crack analysis beyond raster segmentation toward compact, structured, and interoperable engineering information by combining learned structural abstraction with skeleton-derived topology and persistent graph attributes.

\section*{CRediT authorship contribution statement}
\textbf{Qingyu Xian:} Conceptualization, Data curation, Formal analysis, Investigation, Methodology, Resources, Software, Validation, Visualization, Writing – original draft, Writing – review and editing.
\textbf{Weiqin Jiao:} Conceptualization, Formal analysis, Methodology, Software, Validation, Writing – review and editing.
\textbf{Liao Jian:} Formal analysis, Writing – review and editing.

\section*{Declaration of competing interest}
The authors declare that they have no known competing financial interests or personal relationships that could have appeared to influence the work reported in this paper.

\section*{Declaration of Generative AI and AI-assisted technologies in the manuscript preparation process}
During the preparation of this manuscript, the authors used generative AI tools to assist with language editing and improving readability. After using these tools, the authors reviewed and edited the content as needed and take full responsibility for the content of the published article.

% ...

\section*{Data availability}
The data and code that support the findings of this study are available from the corresponding author upon reasonable request.

\bibliographystyle{elsarticle-num-names} 
\bibliography{references}










\end{document}